\pdfoutput=1

\documentclass[10pt,twocolumn,letterpaper]{article}

\usepackage[pagenumbers]{cvpr} 

\usepackage{placeins}

\definecolor{cvprblue}{rgb}{0.21,0.49,0.74}
\usepackage[pagebackref,breaklinks,colorlinks,allcolors=cvprblue]{hyperref}

\def\confName{CVPR}
\def\confYear{2027}

\title{Evolving Gaussian Subspace: Physics-Based Deformation Reconstruction with Adaptive Skinning Weights}

\author{
Yuhan Wu$^{1*}$\quad
Ruihan Gao$^{2*}$\quad
Yiyi Cai$^{3}$\quad
Minchen Li$^{2,4}$\quad
Nobuyuki Umetani$^{1}$\\[0.35em]
$^1$The University of Tokyo \quad
$^2$Carnegie Mellon University \quad
$^3$Institute of Science Tokyo \quad
$^4$Genesis AI\\[0.35em]
{\small $^*$Equal contribution. \qquad Project Page: \url{https://yoharol.github.io/EvolvingGaussianSubspace/}}
}

\begin{document}

\makeatletter
\let\cvpr@maketitle\@maketitle
\def\@maketitle{%
    \cvpr@maketitle
    \vspace*{-0.8em}
    {\centering
        \includegraphics[width=\textwidth]{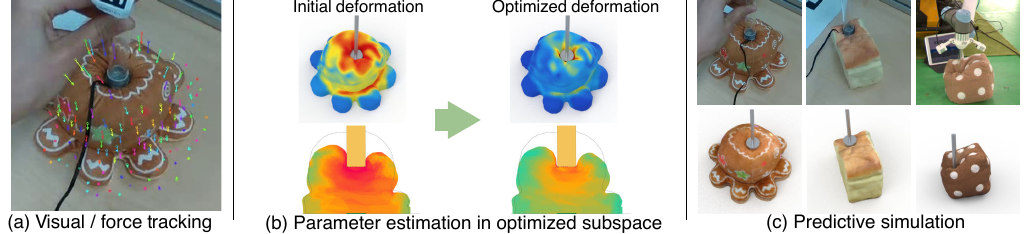}
        \captionof{figure}{\textbf{Evolving Gaussian Subspace} reconstructs predictive models of deformable objects from visual and force observations. (a) As the probe indents the object, we track surface markers and measure the reaction force on the probe. (b) We estimate material parameters in a Gaussian deformation subspace adapted to each observed frame. The initial and optimized deformations show how the estimated parameters localize the response around the probe. (c) With these parameters, we predict deformations under new controls and compare simulations (bottom) with corresponding experiments (top). The upper-right photograph in (c) is from PokeFlex~\cite{obrist2025pokeflex}.}
        \label{fig:teaser}
        \par
    }
    \vspace*{1.0em}
}
\makeatother

\maketitle

\begin{abstract}
Inferring material parameters of deformable objects from real-world
interactions requires repeated equilibrium solves and sensitivity
analyses, which are expensive in full-order finite element models.
We introduce Evolving Gaussian Subspace, an inverse simulation framework
that adapts a low-dimensional deformation subspace to each observed frame.
Within this subspace, Gaussian skinning weights blend local affine
transformations to produce a smooth deformation field.
By jointly optimizing the Gaussian kernels and affine transformations
under the prescribed boundary condition, we adapt the skinning weights
to capture localized deformations caused by probe indentation.
We then hold each frame's adapted subspace fixed and estimate a shared,
spatially varying material field from the observed responses.
We evaluate our method on the public PokeFlex dataset and introduce
PokeRTrace, a benchmark pairing visual observations with force measurements.
The estimated material field predicts responses to unseen interactions
and transfers directly to a full-order finite element model without refitting.
Material identification with our method is approximately $30\times$ faster
than with the full-order finite element method.

\end{abstract}

\section{Introduction}

Recent advances enable faithful visual capture and simulation across diverse geometric representations.
However, matching real-world physical response remains difficult because governing design parameters, such as material properties, are unknown.
Probe indentation (i.e., a poke) reveals both how deformation spreads from the contact region and how much force the object exerts on the probe~\cite{obrist2025pokeflex}.
Inferring these parameters from such observations turns a reconstructed object into a predictive physical asset (Fig.~\ref{fig:teaser}).


%
The challenge lies in the repeated simulation and differentiation for inverse optimization.
Full-order finite element method (FEM) can simulate high-fidelity localized deformation, but requires a volumetric mesh, which makes repeated forward and sensitivity evaluation expensive~\cite{sifakis2012fem} even when design parameters are a small number of material fields.
Reduced skinning models lower this cost by blending local affine transformations~\cite{modi2024simplicits,xiang2026freeform,chen2025vid2sim}, yet their blending weights and resulting deformation spaces are fixed before interaction.
The fixed deformation space may not capture localized deformation induced by poking, forcing material optimization to compensate for the error.

We introduce \emph{evolving Gaussian subspace}, a compact deformation representation tailored to the given interaction.
Each anisotropic Gaussian kernel carries a local affine transformation.
We jointly optimize the kernel geometry and affine transformations, adapting the blending weights to capture the localized response.
After adaptation, we freeze the kernel geometry, leaving a compact degree of freedom for efficient reduced simulation and sensitivity solves, which are repeated over many iterations.
Captured interactions jointly identify shared design parameters through their frozen deformation subspaces.
The identified parameters can be used for a new interaction or be exported directly to FEM simulation without refitting.
%

We evaluate on the public PokeFlex dataset~\cite{obrist2025pokeflex}, where our method achieves the lowest tracking error among evaluated FEM and prior skinning-subspace methods.
We further introduce PokeRTrace (Sec.~\ref{sec:data-collection-pipeline}), a new benchmark pairing multiview surface motion with measured reaction forces under poking.
On PokeRTrace, our method achieves the lowest cross-capture tracking and force errors, and replaying identified parameters in FEM without refitting preserves prediction accuracy. 
Our method reaches an objective value comparable to that of full-order FEM
optimization in approximately one-thirtieth of the time.
In summary, our contributions include

\begin{itemize}
\item \textbf{Adaptive deformation subspace.} A continuous Gaussian subspace that adapts kernel geometry to the physical response while retaining a compact affine state.
\item \textbf{Reduced inverse design.} A physics-constrained formulation that freezes adapted subspaces, identifies shared design parameters through reduced sensitivities, and transfers them across diverse discretizations.
\item \textbf{PokeRTrace benchmark and multi-level validation.} A visual--force poking benchmark and validation protocol combining cross-capture prediction, FEM replay, and matched-material comparisons that separate deformation-space quality, response accuracy and parameter-identification error.
\end{itemize}

\section{Related Works}

\begin{figure*}[!t]
    \centering
    \includegraphics[width=174mm]{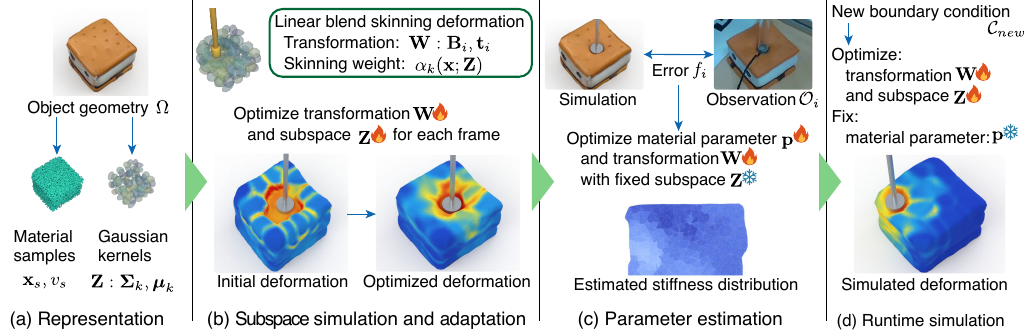}
    \caption{\textbf{Method overview.}
    (a) We sample the input geometry to obtain material points for evaluating the elastic energy and initialize Gaussian kernels to define a compact deformation subspace.
    (b) We model deformation by blending local affine transformations with normalized Gaussian skinning weights. For each observed frame, we jointly optimize the transformations and kernel geometry under the prescribed boundary condition, using fixed reference material parameters. 
    (c) With each frame's adapted subspace fixed, we estimate the shared material parameters by minimizing the discrepancy between simulated and observed responses, updating the affine transformations to maintain equilibrium.
    (d) For a new boundary condition, we fix the estimated material parameters and reoptimize the kernel geometry and affine transformations to predict the deformation.}
    \label{fig:method-overview}
\end{figure*}

\subsection{Deformable and Reduced Simulation}

Finite-element methods remain the standard for accurate deformable-solid
simulation~\cite{sifakis2012fem}. Robust implicit integration improves their
ability to handle stiff materials and large steps, but requires nonlinear
solves on a simulation-ready volumetric mesh~\cite{baraff1998large,martin2011example,li2026physics}.
Modern GPU implementations substantially accelerate FEM with IPC contact through parallel Hessian assembly and Newton--PCG solves~\cite{stiffgipc2025,wang2026agipc}.
Using the state-of-the-art CUDA FEM backend of \texttt{libuipc}~\cite{libuipc2026}, however, we find that states adequate for forward simulation can remain insufficiently stationary for sensitivity analysis and fail to yield a descent direction.

Mesh-free alternatives use particles~\cite{muller2004point,muller2005shape,stomakhin2013MPM,hu2018mlsmpm} or local frames~\cite{gilles2011frame}; recent systems combine them with neural or Gaussian splats for interactive dynamics on reconstructed geometry~\cite{xie2023physgaussian,feng2024pie,luo2025vr}.
Differentiable equilibrium and sensitivity analysis, however, remain unavailable or costly in these systems.

Reduced simulation restricts motion to a compact deformation space.
Classical methods construct linear modal bases~\cite{pentland1989good,barbivc2005real}, whereas nonlinear reduced models learn latent deformation manifolds~\cite{fulton2019latent,chen2022crom,chang2023licrom,zong2023neural}.
Skinning offers a direct alternative across meshes and mesh-free geometry, built from geometric weights~\cite{jacobson2011bounded}, eigenmodes~\cite{benchekroun2023FastComplemDynamics,xiang2026freeform}, or neural fields~\cite{modi2024simplicits}.
Most closely related, Vid2Sim~\cite{chen2025vid2sim} learns neural skinning
weights and a separate deformation-gradient field from video, then jointly
refines them during reconstruction. Because the fields are independent, its
physical gradient need not equal the spatial derivative of the skinning map.
As shown in Sec.~\ref{sec:experiments-subspace}, this inconsistency can severely underestimate elastic energy and yield an inaccurate physical response.
Our method instead derives the deformation gradient analytically from a single continuous field and tailors a fixed-size Gaussian basis to each prescribed interaction through physics.
Subspace enrichment activates selected full-space degrees of freedom~\cite{teng2015subspace,trusty2024trading}, enlarging the active state during the solve.

\subsection{Deformation and Material Identification}

Non-rigid reconstruction recovers time-varying geometry through volumetric fusion, neural deformation fields, dynamic Gaussians, or sparse motion scaffolds~\cite{newcombe2015dynamicfusion,innmann2016volumedeform,tretschk2021nrnerf,luiten2024dynamic3dgs,lei2025mosca}, while point trackers estimate persistent image correspondences under deformation and occlusion~\cite{doersch2023tapir,karaev2025cotracker3}. These methods provide geometric observations, but motion alone does not determine material properties or reaction forces.

Physical system identification bridges this gap by fitting deformable simulators to observed motion and interactions.
Classical inverse-elasticity methods estimate material parameters from captured deformations, RGB-D observations, dynamic motion, or vibrations~\cite{wang2015deformation,hahn2019real2sim,
weiss2020material,feng2022vibration}.
Recent systems instead recover simulation-ready properties from video using particle simulation, neural radiance fields, Gaussian representations, or learned priors~\cite{chen2022virtual,li2023pacnerf,zhong2024springgaus,cai2024gic,jiang2025phystwin,zhao2025masiv,zhang2024physdreamer,chen2025vid2sim}.
PokeFlex additionally provides deformation observations and measured interaction wrenches~\cite{obrist2025pokeflex}.
Our method jointly uses screened multiview tracks and calibrated forces while adapting a compact physical space to each interaction.

\section{Method}

We estimate the material parameters of a physical object from observations of multiple interactions.
As illustrated in Fig.~\ref{fig:method-overview}, we formulate material identification as a physics-constrained optimization problem.
For each interaction, we construct an evolving Gaussian subspace to represent the deformation in the repeated equilibrium and sensitivity solves required for material identification.

\subsection{Physics-Constrained Optimization}
\label{sec:equilibrium-constrained-optimization}
Let $\mathbf{p}$ denote the unknown material parameters shared across all interactions.
For each frame $i$, we prescribe a boundary condition $\mathcal{C}_i$ (e.g., the position of the probe tip) and record the corresponding response $\mathcal{O}_i$ (e.g., 2D marker positions in the video and the reaction force on the probe).
We represent the simulated deformation in frame $i$ by a map $\mathbf{y}_i(\mathbf{X}) = \mathbf{y}(\mathbf{X};\boldsymbol{\Theta}_i)$ from a reference position $\mathbf{X}$ to its deformed position, where $\boldsymbol{\Theta}_i$ denotes the deformation parameters
for that frame.

Given $N$ frames, we estimate $\mathbf{p}$ by solving
\begin{equation}
    \begin{aligned}
    \min_{\mathbf{p},\{\boldsymbol{\Theta}_i\}_{i=1}^{N}}\quad
        &\sum_{i=1}^{N}f_i\big(\mathbf{y}(\mathbf{X};\boldsymbol{\Theta}_i),\mathbf{p};\mathcal{O}_i\big) \\
    \mathrm{s.t.}\quad
        &\mathbf{r}_i(\boldsymbol{\Theta}_i,\mathbf{p};\mathcal{C}_i)=\mathbf{0},
        \quad i=1,\ldots,N,
    \end{aligned}
    \label{eq:constrained-objective}
\end{equation}
where $f_i$ measures the discrepancy between the simulated and observed
responses, and $\mathbf{r}_i$ is the equilibrium residual.
We focus on static equilibrium in the main text and describe
time-discretized dynamics in the supplementary material.

The equilibrium constraint implicitly defines each state $\boldsymbol{\Theta}_i$ as a function of $\mathbf{p}$.
Updating $\mathbf{p}$ therefore requires repeated equilibrium solves and sensitivity analyses involving the state Jacobian $\partial\mathbf{r}_i/\partial\boldsymbol{\Theta}_i$.
The key difficulty is that reliable sensitivity analysis requires the
equilibrium condition $\mathbf{r}_i=\mathbf{0}$ to be satisfied to extremely high precision. A state accurate enough for forward simulation may still be
insufficiently stationary to yield reliable inverse gradients.
A fixed reduced space lowers the cost but may poorly resolve localized deformations induced by an interaction.
Such errors can bias the material estimates and limit their accuracy when used with a different discretization.
We therefore adapt a separate Gaussian subspace to the deformation in each observed frame before estimating the shared material parameters $\mathbf{p}$.

\begin{figure}[b!]
    \centering
    \includegraphics[width=\linewidth]{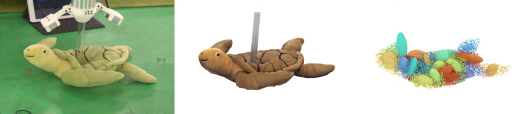}
    \caption{\textbf{Continuous physical representation.}
    Left to right: a captured interaction, its reconstructed surface, and the corresponding deformed sample--kernel representation.}
    \label{fig:sampling-initialization}
\end{figure}

\subsection{Evolving Gaussian Subspaces}
\label{sec:continuous-gaussian-subspace}
\label{sec:deformation_representation}
\label{sec:adaptive-subspace}

\paragraph{Sampling and initialization.}
\label{sec:discretization-initialization}
\label{sec:kernel_init}
We sample the rest object into material points
$\{(\mathbf{X}_s,v_s)\}_{s=1}^{S}$, where
$\mathbf{X}_s\in\mathbb{R}^3$ is a rest coordinate and $v_s>0$ its associated volume weight.
To cover these samples, we initialize $K$ Gaussian kernels by volume-weighted clustering of the rest coordinates $\mathbf{X}_s$.
Each kernel carries a local affine map, and normalized Gaussian weights blend
these maps into a continuous deformation field.
As illustrated in Fig.~\ref{fig:sampling-initialization}, the same field
transports both material samples and arbitrary surface queries.
Procedural sampling, clustering, and initialization details are provided in the
supplementary material.

\paragraph{Gaussian deformation field.}
\label{sec:gaussian-pou}
\label{sec:kernel-centered-affine}
Physics evaluation and optimization require a smooth deformation field with analytic derivatives.
Visual 3DGS typically represents the splat's covariance through separate rotation and scale coordinates~\cite{kerbl3Dgaussians}. 
For joint optimization of kernel shapes and affine transformations, we instead parameterize each physical Gaussian kernel by a center
$\boldsymbol{\mu}_k\in\mathbb{R}^3$ and a covariance matrix
$\boldsymbol{\Sigma}_k$, using a symmetric log-covariance
$\mathbf{H}_k\in\mathrm{Sym}(3)$ as
\begin{equation}
    \boldsymbol{\Sigma}_k=\exp(\mathbf{H}_k)\succ 0.
    \label{eq:log-covariance}
\end{equation}
This construction keeps $\boldsymbol{\Sigma}_k$ positive definite while remaining smooth in $\mathbf{H}_k$.
For a rest coordinate $\mathbf{X}$, define the local offset
$\boldsymbol{\xi}_k(\mathbf{X})=\mathbf{X}-\boldsymbol{\mu}_k$.
We normalize the Gaussian kernel values to obtain skinning weights
that form a partition of unity,
\begin{equation}
    \alpha_k(\mathbf{X})
    =\frac{\exp\!\left(-\tfrac12\boldsymbol{\xi}_k^\top
      \boldsymbol{\Sigma}_k^{-1}\boldsymbol{\xi}_k\right)}
    {\sum_{j=1}^{K}\exp\!\left(-\tfrac12\boldsymbol{\xi}_j^\top
      \boldsymbol{\Sigma}_j^{-1}\boldsymbol{\xi}_j\right)}.
    \label{eq:gaussian-pou}
\end{equation}
Each kernel defines a local affine displacement field with linear component $\mathbf{B}_k\in\mathbb{R}^{3\times3}$ and translation
$\mathbf{t}_k\in\mathbb{R}^3$.
Blending these displacements yields the deformation map
\begin{align}
    \mathbf{d}_k(\mathbf{X})
        &=\mathbf{B}_k\boldsymbol{\xi}_k(\mathbf{X})+\mathbf{t}_k,\label{eq:local-affine-displacement}
        \\
    \mathbf{y}(\mathbf{X})
        &=\mathbf{X}+\sum_{k=1}^{K}
          \alpha_k(\mathbf{X})\mathbf{d}_k(\mathbf{X}),
    \label{eq:deformation-map}
\end{align}

\begin{figure}[t!]
    \centering
    \includegraphics[width=\linewidth]{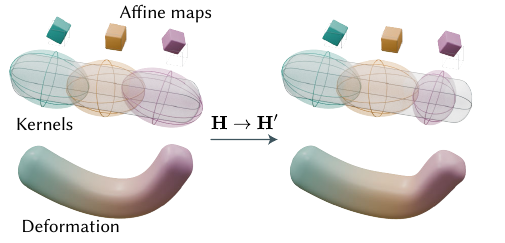}
    \caption{\textbf{Gaussian deformation subspace.}
    Gaussian kernels blend local affine transformations into a smooth field; changing kernel geometry changes the resulting deformation space.}
    \label{fig:explain}
\end{figure}

We collect kernel geometry as
$\mathbf{Z}=(\boldsymbol{\mu},\mathbf{H})$ and affine coordinates as
$\mathbf{W}=(\mathbf{B},\mathbf{t})\in\mathbb{R}^{12K}$.
For fixed $\mathbf{Z}$, \eqref{eq:deformation-map} is linear in $\mathbf{W}$ and defines a compact linear blend skinning subspace; optimizing $\mathbf{Z}$ moves and reshapes its basis functions, adapting the subspace to the task (see Fig.~\ref{fig:explain}).

\paragraph{Continuum mechanics.}
\label{sec:continuum-mechanics}
\label{sec:energy}
We model the object as a hyperelastic continuum with rest domain $\Omega$ and elastic energy density $\Psi(\mathbf{F};\mathbf{p})$ per unit rest volume, where $\mathbf{F}=\partial\mathbf{y}/\partial\mathbf{X}$ is the deformation gradient.
We approximate the elastic energy by summing over the material samples with volume weights $v_s$:
\begin{equation}
    \begin{aligned}
    E_{\mathrm{elastic}}(\mathbf{Z},\mathbf{W};\mathbf{p})
        &=\int_{\Omega}
          \Psi\!\left(
          \mathbf{F}(\mathbf{X};\mathbf{Z},\mathbf{W});\mathbf{p}\right)
          \,\mathrm{d}\mathbf{X} \\
        &\approx\sum_{s=1}^{S}v_s
          \Psi\!\left(
          \mathbf{F}(\mathbf{X}_s;\mathbf{Z},\mathbf{W});\mathbf{p}\right).
    \end{aligned}
    \label{eqn:elastic_energy}
\end{equation}
By \eqref{eq:local-affine-displacement}, the spatial derivative of $\mathbf{d}_k$ is $\mathbf{B}_k$.
Applying the product rule to \eqref{eq:deformation-map} thus gives
\begin{equation}
    \mathbf{F}(\mathbf{X})
    =\mathbf{I}+\sum_{k=1}^{K}\left\{
      \alpha_k(\mathbf{X})\mathbf{B}_k
      + \mathbf{d}_k(\mathbf{X}) \otimes
        \nabla_{\!\mathbf{X}}\alpha_k(\mathbf{X})
      \right\},
    \label{eq:deformation-gradient}
\end{equation}
where $\mathbf{I}$ is a $3\times3$ identity matrix.
This closed-form gradient lets us evaluate the energy density independently at each material sample in parallel, without finite differences or mesh connectivity.
For frame $i$, we add positional control penalties and, when applicable, contact potentials evaluated on the same samples to obtain the total potential energy
$E_{\mathrm{phys}}(\mathbf{Z},\mathbf{W};\mathbf{p},\mathcal{C}_i)$.

\paragraph{Subspace adaptation.}
\label{sec:solvers}
\label{sec:vpgn}

Before material identification, we adapt a separate subspace to each frame $i$ using its prescribed boundary condition $\mathcal{C}_i$ and fixed reference material parameters $\mathbf{p}_{\mathrm{ref}}$.
We jointly optimize the kernel geometry $\mathbf{Z}$ and local affine coordinates $\mathbf{W}$ by minimizing the total potential energy,
\begin{equation}
    (\mathbf{Z}_i^*,\bar{\mathbf{W}}_i)
    =\arg\min_{\mathbf{Z},\mathbf{W}}
      E_{\mathrm{phys}}\!\left(
      \mathbf{Z},\mathbf{W};
      \mathbf{p}_{\mathrm{ref}},\mathcal{C}_i\right),
    \label{eq:task-adaptation}
\end{equation}
Here, $\mathbf{Z}$ determines the deformation basis, and $\mathbf{W}$ specifies a deformation within that basis.
Even with analytic gradients, L-BFGS may require many iterations to meet a tight equilibrium tolerance.
We therefore use a Gauss--Newton quadratic model.

\begin{figure}[t]
    \centering
    \includegraphics[width=\linewidth]{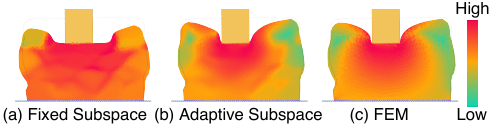}
    \caption{\textbf{Response to localized deformation.} Color indicates elastic energy density. The adaptive Gaussian subspace (b) closely reproduces the localized energy distribution in the FEM reference (c). The fixed Gaussian subspace (a) fails to capture the local deformation and spreads the energy throughout the object.}
    \label{fig:reduced-equilibrium}
\end{figure}

Let $\boldsymbol{\Theta}=(\mathbf{Z},\mathbf{W})$ collect the deformation
parameters, and let $\mathbf{J}_{\boldsymbol{\Theta}}
=\partial\mathbf{y}/\partial\boldsymbol{\Theta}$ denote the Jacobian
of the deformation field with respect to these parameters.
For fixed $\mathbf{p}_{\mathrm{ref}}$ and $\mathcal{C}_i$,
$E_{\mathrm{phys}}$ depends on $\boldsymbol{\Theta}$ through the
deformation field $\mathbf{y}$.
The chain rule gives the exact gradient.
Dropping the terms involving second derivatives of $\mathbf{y}$
with respect to $\boldsymbol{\Theta}$ gives the Gauss--Newton
approximation to the Hessian,
\begin{eqnarray}
    \nabla_{\boldsymbol{\Theta}}E_{\mathrm{phys}}
    &=&\mathbf{J}_{\boldsymbol{\Theta}}^\top
     \nabla_{\mathbf{y}}E_{\mathrm{phys}},\\
    \nabla_{\boldsymbol{\Theta}}^2 E_{\mathrm{phys}}
    &\approx&
    \mathbf{J}_{\boldsymbol{\Theta}}^\top
    \nabla_{\mathbf{y}}^2 E_{\mathrm{phys}}
    \mathbf{J}_{\boldsymbol{\Theta}}.
    \label{eq:gn-model}
\end{eqnarray}
Here, derivatives with respect to $\mathbf{y}$ denote variations of the deformation field.
Our GPU implementation evaluates the sample contributions to the gradient and Hessian approximation in parallel and solves the Gauss--Newton system using preconditioned conjugate gradients, enabling real-time adaptation.
After adaptation, we fix $\mathbf{Z}_i^*$ for each frame
(Fig.~\ref{fig:reduced-equilibrium}).
During material identification, only the $12K$ affine coordinates $\mathbf{W}_i$ vary within this fixed subspace.

\subsection{Material Parameter Identification}
\label{sec:frozen-equilibrium}
\label{sec:inverse-design}

With the kernel geometry $\mathbf{Z}_i^*$ fixed for each frame, we minimize the total observation loss $\sum_{i=1}^{N} f_i$ over the shared material parameters $\mathbf{p}$ to obtain $\mathbf{p}^*$.
For a given $\mathbf{p}$, the equilibrium coordinates
$\mathbf{W}_i^*(\mathbf{p})$ satisfy
\begin{equation}
    \mathbf{r}_i(\mathbf{W}_i^*(\mathbf{p}),\mathbf{p};\mathcal{C}_i)
    = \mathbf{0},
    \label{eq:frozen-equilibrium}
\end{equation}
where $\mathbf{r}_i = \nabla_{\mathbf{W}_i} E_{\mathrm{phys}}$
is evaluated with $\mathbf{Z}_i^*$ fixed.

Implicit differentiation of \eqref{eq:frozen-equilibrium} gives the dependence of the equilibrium coordinates on $\mathbf{p}$.
To evaluate the resulting loss gradient, we solve for the adjoint variable $\boldsymbol{\lambda}_i$ and compute the gradient as
\begin{equation}
    \begin{aligned}
    \left(\frac{\partial\mathbf{r}_i}{\partial\mathbf{W}_i}\right)^\top
        \boldsymbol{\lambda}_i
        &= \nabla_{\mathbf{W}_i} f_i, \\
    \frac{\mathrm{d}f_i}{\mathrm{d}\mathbf{p}}
        &= \nabla_{\mathbf{p}} f_i
         - \left(\frac{\partial\mathbf{r}_i}{\partial\mathbf{p}}\right)^\top
           \boldsymbol{\lambda}_i .
    \end{aligned}
    \label{eq:reduced-adjoint}
\end{equation}
All derivatives are evaluated at $\mathbf{W}_i^*(\mathbf{p})$, and $\nabla_{\mathbf{p}} f_i$ denotes the partial gradient at fixed $\mathbf{W}_i$.
Each frame requires one adjoint solve with a $12K \times 12K$ matrix.

To predict the response to a new control $\mathcal{C}_{\mathrm{new}}$,
we fix the identified material parameters $\mathbf{p}^*$ and jointly optimize the kernel geometry $\mathbf{Z}$ and affine coordinates $\mathbf{W}$.
The identified material field is defined over the rest domain
independently of the Gaussian discretization, so we can also sample it directly in a conforming FEM model for simulation and validation across discretizations.

\section{Data Collection Pipeline}
\label{sec:data-collection-pipeline}

\begin{figure}[!t]
    \centering
    \includegraphics[width=\columnwidth]{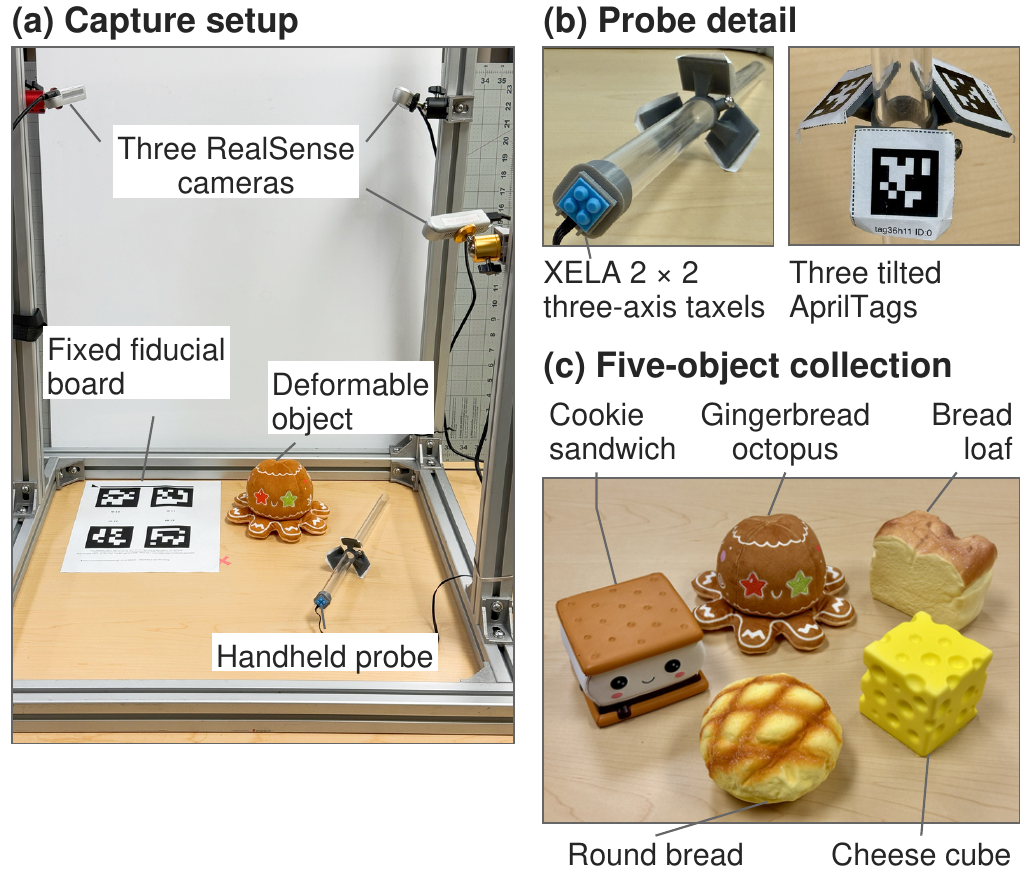}
    \caption{\textbf{PokeRTrace acquisition.}
    (a) Three calibrated cameras observe a secured object and instrumented probe.
    (b) Fiducials recover probe pose while a tactile array measures 3D reaction force.
    (c) Five objects, including three with paired acquisitions for cross-capture evaluation.}
    \label{fig:pokertrace-capture}
\end{figure}

We introduce PokeRTrace, a five-object real-world benchmark pairing
multiview surface motion with measured 3D reaction forces for physical
reconstruction. As shown in Fig.~\ref{fig:pokertrace-capture}, three calibrated
cameras observe a secured object, a fixed tabletop fiducial board, and a tagged
force-sensing probe. The system records surface trajectories, probe poses, and
calibrated forces in a common metric frame during quasi-static pokes and holds.

\begin{figure*}[t]
    \centering
    \includegraphics[width=\textwidth]{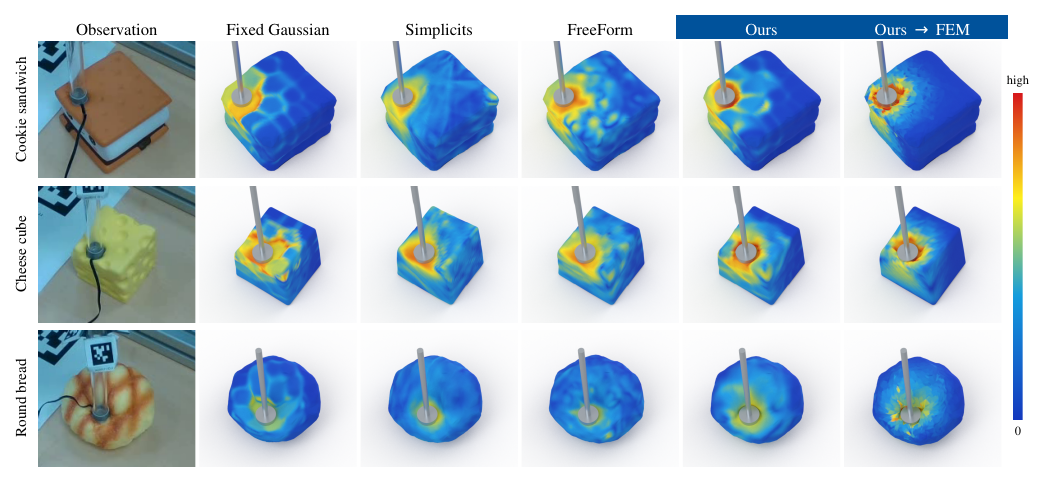}
    \caption{\textbf{Cross-capture prediction and transfer on PokeRTrace.}
    Each row uses a material identified from the object's other capture; all
    predictions start from rest under the shown probe control. The blue headers
    mark our native prediction and the same material replayed in FEM without
    refitting; colors encode elastic-energy density on a scale shared within
    each row.}
    \label{fig:experiments-pokinglab}
\end{figure*}

In our experiments, $\mathbf{p}$ parameterizes a rest-space stiffness field, and each $f_i$ matches tracked surface geometry and the measured 3D reaction force in $\mathcal{O}_i$.
Each capture maps directly to the inverse formulation. A rest scan registered through the tabletop board provides the undeformed \emph{reference template}; the template and its attachment region define simulation geometry and support conditions. For frame $i$, the tracked probe pose defines the prescribed control $\mathcal{C}_i$. 
We track template-surface points independently across the rectified RGB videos with online CoTracker3~\cite{karaev2025cotracker3}, screen
the resulting tracks, and triangulate world-space positions when at least two views support an observation. These tracks, their available 3D positions, and the calibrated 3D reaction force jointly define the observation $\mathcal{O}_i$.

PokeRTrace spans five deformable objects, three with paired, independently
recorded captures for cross-capture evaluation. We independently check metric
scale, tracking drift, multiview reprojection consistency, and contact locations
against the table plane and object envelope. Section~\ref{sec:experiments}
defines the evaluation protocol; calibration, registration, tracking, and point
selection are detailed in Supplementary
Section~\ref{sec:data-collection-pipeline-supplement}.

\section{Experiments}
\label{sec:experiments}

Our experiments follow the causal structure of the method.
We first evaluate matched-material representation accuracy by holding material
and control fixed across deformation spaces.
Then, we evaluate inverse identification and cross-capture prediction, and test
whether each identified material remains accurate under same-material FEM
replay.
Finally, we examine computational efficiency, deformation-space capacity, and
a detailed FEM comparison.

\begin{figure*}[!t]
    \centering
    \includegraphics[width=174mm]{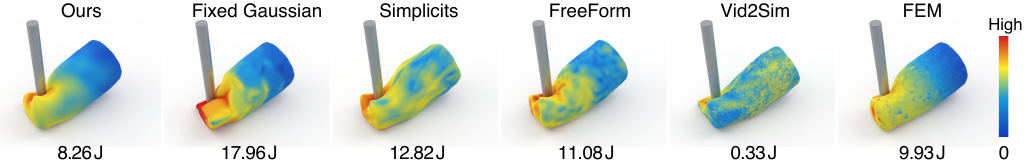}
\caption{\textbf{Comparison of deformation fields.}
We compare our adaptive Gaussian subspace, a fixed Gaussian subspace,
Simplicits~\cite{modi2024simplicits}, FreeForm~\cite{xiang2026freeform},
and Vid2Sim~\cite{chen2025vid2sim} against a full-order FEM reference for a
representative PokeFlex indentation. All methods use the same material
parameters and probe position. Colors indicate elastic energy density on a
common scale. Values below report total elastic energy.}    
    \label{fig:experiments-representation}
\end{figure*}

\begin{table}[t]
    \centering
    \caption{\textbf{Prediction and cross-discretization transfer.}
    Native predictions use each method's deformation space; FEM replay solves
    from rest with the identified material and no refitting. Track is measured
    in pixels for PokeRTrace and millimeters for PokeFlex; force is relative
    reaction-force error (\%), and $\Delta x$ is measured in millimeters. Bold
    marks the best reduced method.}
    \label{tab:experiments-main}
    \setlength{\tabcolsep}{2.2pt}
    \footnotesize
    \begin{tabular}{@{}lrrrrr@{}}
        \toprule
        & \multicolumn{2}{c}{Native} &
          \multicolumn{2}{c}{FEM replay} & \multicolumn{1}{c}{Transfer} \\
        \cmidrule(lr){2-3}\cmidrule(lr){4-5}\cmidrule(l){6-6}
        Method & Track & Force & Track & Force & $\Delta x$ \\
        \midrule
        \multicolumn{6}{l}{\textit{PokeRTrace ($K=64$, track in px)}} \\
        Ours       & \textbf{3.60} & \textbf{9.72} & \textbf{3.52} & \textbf{8.63} & \textbf{1.02} \\
        Fixed      & 4.47 & 14.36 & 3.53 & 47.10 & 2.59 \\
        Simplicits & 4.26 & 20.01 & 3.61 & 40.81 & 1.99 \\
        FreeForm   & 4.36 & 26.34 & 3.63 & 33.02 & 1.85 \\
        FEM        & 3.94 & 13.52 & 3.94 & 13.52 & 0.00 \\
        \midrule
        \multicolumn{6}{l}{\textit{PokeFlex ($K=32$, track in mm)}} \\
        Ours       & \textbf{15.47} & 13.63 & 15.64 & \textbf{20.43} & \textbf{3.90} \\
        Fixed      & 18.94 & \textbf{9.99} & 16.78 & 51.57 & 10.31 \\
        Simplicits & 17.19 & 13.72 & 16.28 & 43.67 & 10.68 \\
        FreeForm   & 16.19 & 13.89 & \textbf{15.61} & 31.70 & 5.28 \\
        FEM        & 18.28 & 19.00 & 18.28 & 19.00 & 0.00 \\
        \bottomrule
    \end{tabular}
\end{table}

\subsection{Experimental Protocol}

\paragraph{Datasets.}
PokeRTrace contains three objects with two independently captured five-poke
takes per object: one take identifies a shared material field, and all five
pokes of the other take serve as cross-capture validation.
Because the evaluation takes were exposed during development, we refer to this
protocol as validation rather than a blind test.
PokeFlex~\cite{obrist2025pokeflex} provides 34 pokes across multiple objects. We manually select seven objects with enough tracking information, and pick one held-out poke per object for prediction evaluation.
Relative to PokeRTrace's complete independent five-poke take, this is a narrower
and more variable per-object prediction test.
Every prediction begins from rest using only the prescribed control.

\paragraph{Simulation Setups.}
Our method uses $K=64$ kernels on PokeRTrace and $K=32$ on PokeFlex.
For PokeRTrace and PokeFlex, $\mathbf{p}$ parameterizes a spatially varying
anisotropic Green-strain energy. PokeFlex additionally includes one uniform
tension-only surface coefficient. The complete energy, field parameterization,
regularization, and initialization are detailed in the supplementary material.
For inverse identification, we compare against Fixed Gaussian,
Simplicits~\cite{modi2024simplicits}, FreeForm~\cite{xiang2026freeform}, and
FEM~\cite{libuipc2026}. We additionally evaluate
Vid2Sim~\cite{chen2025vid2sim} in the matched representation experiment in
Sec.~\ref{sec:experiments-subspace}.
For FEM, we further refine each GPU equilibrium state before sensitivity evaluation.
Fixed Gaussian skips task adaptation and keeps the initial kernel geometry
during material optimization.
All reduced methods use the same material model, observations, and controls,
while independently fitted FEM serves as the full-order reference.
Each method first predicts in its native deformation space, where we report
tracked-point RMS and relative reaction-force error. 
We then replay the same identified material from rest in FEM under the same control and report the corresponding errors together with $\Delta x$, the RMS nodal-position difference between the reduced prediction and its same-material FEM replay. This measures consistency across deformation spaces.
All methods use the same 40-second budget for material optimization.
All experiments are performed on an Intel Core i7-14700KF CPU and an NVIDIA
GeForce RTX 3090 GPU.

\subsection{Representation Accuracy}
\label{sec:experiments-subspace}

We evaluate representation accuracy without observation fitting. Given
the same PokeFlex reference material $\mathbf{p}_{\mathrm{ref}}$ and probe
control, each representation solves the same localized indentation.
Compared with the FEM reference, our task-adapted space achieves a displacement RMS of $3.50$ mm and a deformation-gradient RMS of $0.169$, both the lowest among the reduced spaces.
Figure~\ref{fig:experiments-representation} visualizes a representative
interaction. Fixed Gaussian, Simplicits, and FreeForm produce diffuse or
misdirected responses, whereas our adapted kernels recover the localized
deformation observed in FEM.

Vid2Sim~\cite{chen2025vid2sim} is compared under the same setting. We apply its skinning-adaptation pipeline to this physics task, jointly adapting the neural skinning and its separately parameterized Neural Jacobian. The relative RMS discrepancy between the learned and geometric deformation gradients reaches $23.85\%$. The Neural Jacobian assigns only $0.334$ J of elastic energy to this deformation, whereas the same deformation evaluated with the spatial derivative of the skinning field stores $7.367$ J, $22.0\times$ higher. The resulting response also differs substantially from FEM.
Supplementary material includes further comparison on Vid2Sim's original 12-object
future-frame benchmark, where ours obtains better future state prediction.

\subsection{Material Identification}

\begin{figure}[t]
    \centering
    \includegraphics[width=\columnwidth]{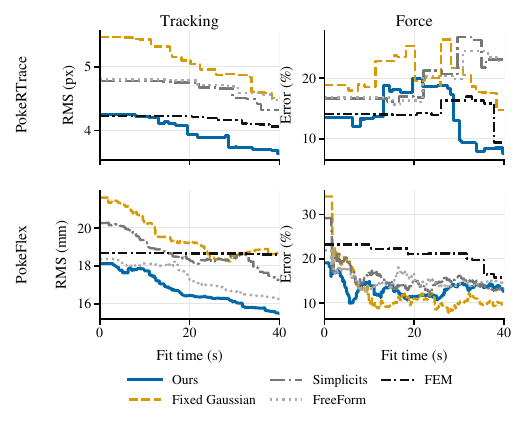}
    \caption{\textbf{Observation error during material fitting.} Mean validation errors over 40 seconds of fitting. Tracking RMS error is measured in pixels for PokeRTrace and millimeters for PokeFlex. Reaction-force error is reported as a percentage. At $t=0$, each method uses its initial scalar force scale.}
    \label{fig:experiments-convergence}
\end{figure}

\begin{figure}[t]
    \centering
    \includegraphics[width=\columnwidth]{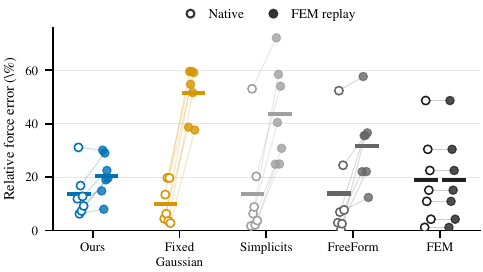}
    \caption{\textbf{Force consistency under FEM replay.}
    Relative reaction-force errors for seven held-out PokeFlex interactions.
    Each line connects one object's native prediction to its same-material FEM
    replay; horizontal bars show object-equal means. Replay starts from rest
    without refitting.}
    \label{fig:experiments-force-transfer}
\end{figure}

Figure~\ref{fig:experiments-convergence} tracks validation error throughout
material fitting. Our task-adapted space reaches the lowest final tracking
error on both datasets and the lowest native PokeRTrace reaction-force error.
PokeFlex reveals a more instructive distinction: Fixed Gaussian attains the
lowest native force error ($9.99\%$ versus our $13.63\%$), but its error rises
to $51.57\%$ when the same material is replayed in FEM. Ours instead yields a
$20.43\%$ replay error and the smallest reduced-method gap,
$\Delta x=3.90$ mm. FreeForm is marginally lower in replay tracking
($15.61$ versus $15.64$ mm), so the ranking remains metric dependent
(Table~\ref{tab:experiments-main}). This reversal shows that low native force
error in a fixed space can arise when the material compensates for deformation-
space error; the per-object distributions in
Fig.~\ref{fig:experiments-force-transfer} show that this fit does not remain
consistent under an independent FEM solve.

\subsection{Cross-Capture Prediction}

For PokeRTrace, we identify a shared material field from one capture and apply
it to all five controls in the other independent capture, giving 15 predictions
in total. Every method starts from rest and receives only the shown probe
control. Across these cases, ours ranks first in both native tracking and
reaction-force error ($3.60$ px and $9.72\%$), while preserving the localized
response observed around the new contact
(Fig.~\ref{fig:experiments-pokinglab}, Table~\ref{tab:experiments-main}).
Replaying the same material in FEM without refitting further improves the
result to $3.52$ px and $8.63\%$, with the smallest reduced-method gap of
$\Delta x=1.02$ mm. This replay is also more accurate on both reported metrics
than independently fitted FEM ($3.94$ px and $13.52\%$) in this protocol,
whereas all three task-independent spaces incur higher force errors after FEM
replay. The identified material therefore explains the captured interaction
outside the reduced trajectory, rather than only reproducing its native solve.

\subsection{Full-Order Inverse Optimization}

As demonstrated in Fig.~\ref{fig:experiments-convergence}, FEM converges slowly and does not reach the final objective within the 40-second budget.
We therefore extend the PokeFlex fit to 40 minutes and compare native GPU FEM as fast solves, FEM with strict equilibrium refinement, our reduced optimization, and the same reduced material checkpoints replayed in FEM.

\begin{figure}[t]
    \centering
    \includegraphics[width=\columnwidth]{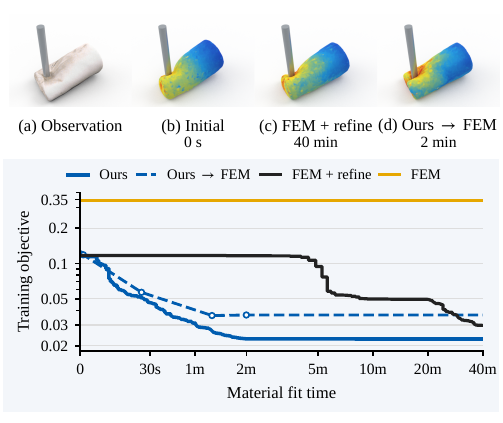}
    \caption{\textbf{Full-order inverse optimization.}
    Top: observed and simulated PokeFlex responses at the indicated material-fit
    times; colors show elastic energy density. Bottom: training objective over
    material-fit time. FEM uses the native GPU equilibrium states, while
    FEM+refine applies strict equilibrium refinement. Ours$\rightarrow$FEM
    replays selected material checkpoints in FEM. }
    \label{fig:experiments-fem-sensitivity}
\end{figure}

As shown in Fig.~\ref{fig:experiments-fem-sensitivity}, the native GPU FEM generates states sufficiently accurate for forward simulation, but insufficiently stationary
for reliable sensitivities, leading to invalid descent direction.
Thus we perform high-precision equilibrium refinement on CPU. Descent can be recovered, but full-order optimization progresses through long plateaus separated by a few
accepted drops.
When replayed in refined FEM, our material optimization reaches an objective
of approximately $0.036$ in about one minute, whereas FEM+refine requires
roughly 30 minutes to reach the same objective.
To compare the update directions directly, we additionally evaluate both
methods from a common initialization. The first reduced material update has
cosine similarity $0.946$ with the negative refined-FEM gradient.
The acceleration is therefore not obtained by optimizing an incompatible reduced objective. The adaptive subspace yields material updates that remain descent directions for the full-order FEM objective.

\section{Conclusion}

We presented Evolving Gaussian Subspace, a physics-constrained inverse-design
framework that adapts Gaussian kernels and local affine
transformations to each observed frame, then fixes the kernels to identify
shared material parameters from surface motion and reaction forces.
Experiments on PokeRTrace and PokeFlex show that task adaptation improves
tracking, localized deformation and prediction accuracy.
The identified material field predicts responses to new controls and transfers directly to FEM without refitting.
Moreover, material updates obtained within our subspace remain effective descent directions for the full-order reference FEM.

\paragraph*{Limitations and Future Work}
Uncertainty in geometry, measurements, and controls, together with
simplified contact and support models, limits material identifiability.
Our Gaussian subspace defines a smooth continuous deformation field, so
fixed sampling and kernel budgets can miss thin geometric features. 
Future work includes uncertainty-aware interaction design,
adaptive resolution, richer contact models, and extensions to dynamic interactions, self-collision, and topology changes.

\section*{LLM Usage Statement}

We used OpenAI Codex and Google Gemini as interactive assistants for experiment design and diagnosis, code drafting, figure composition, and manuscript editing.
The authors defined the research questions and methods, executed all experiments, and inspected all generated code and visualizations. 
The authors revised and modified all text, figures, and conclusions.

\section*{Acknowledgments}

We thank Gengshan Yang for helpful comments and discussion.
This work was supported in part by JST SPRING, Grant Number JPMJSP2108, and JST ASPIRE, Grant Number JPMJAP2401.
Ruihan Gao is supported by the A*STAR National Science Scholarship (Ph.D.), and Minchen Li acknowledges Genesis AI for the gift funding.

{
    \small
    \bibliographystyle{ieeenat_fullname}
    \bibliography{sample-base}
}


\clearpage
\appendix
\maketitlesupplementary
\setcounter{page}{1}
\renewcommand{\thepage}{S\arabic{page}}
\setcounter{figure}{0}
\renewcommand{\thefigure}{S\arabic{figure}}
\renewcommand{\theHfigure}{S\arabic{figure}}
\setcounter{table}{0}
\renewcommand{\thetable}{S\arabic{table}}
\renewcommand{\theHtable}{S\arabic{table}}
\setcounter{equation}{0}
\renewcommand{\theequation}{S\arabic{equation}}
\renewcommand{\theHequation}{S\arabic{equation}}

This supplement provides the implementation details of our method and additional experimental results. Section~\ref{sec:supp-method} describes the physical model, analytic derivatives, and numerical solvers; Sec.~\ref{sec:data-collection-pipeline-supplement} explains data acquisition and observation construction. Section~\ref{sec:supp-results} reports complete per-object evaluations and matched comparisons. Section~\ref{sec:supp-analysis} presents ablation studies and mechanism analyses. Section~\ref{sec:supp-dynamics} extends the formulation to dynamic simulation and video prediction, and Sec.~\ref{sec:supp-limitations} discusses remaining limitations.

\section{Method Details}
\label{sec:supp-method}

This section details our quasi-static reconstruction pipeline. We first specify sampling and Gaussian kernel initialization, followed by the material model, controls, and inverse optimization objectives.
We then describe the numerical solvers across the pipeline, and conclude with analytic derivatives necessary for implementation.

\subsection{Sampling and Kernel Initialization}
\label{sec:supp-gaussian-field}
We discretize the rest object using $S = 20{,}000$ fixed interior samples with uniform volume weights $v_s = V/S$, where $V$ is the approximated object volume. On the object surface, we use rest-area boundary samples to evaluate probe controls, ground support, and---on PokeFlex---the surface elastic energy ($8{,}192$ samples).

Then we initialize $K$ Gaussian kernels ($K=64$ on PokeRTrace, $K=32$ on PokeFlex) by applying geodesic $k$-means++ to the volume samples. Assigning each sample to its nearest center yields cluster mass $m_k$, centroid $\boldsymbol{\mu}_k$, and sample covariance
\begin{equation}
    \mathbf{C}_k = \frac{1}{m_k}\sum_{s\in\mathcal{S}_k} v_s(\mathbf{X}_s - \boldsymbol{\mu}_k)(\mathbf{X}_s - \boldsymbol{\mu}_k)^\top.
\end{equation}
We initialize each kernel covariance from the eigendecomposition of $\mathbf{C}_k$ so that the initial kernels reflect the local geometry. This initialization is intended only to provide a roughly uniform starting distribution across the object; during subspace adaptation, kernel positions and shapes evolve freely and are not constrained to conform to the object's shape.

\subsection{Material Model and Boundary Conditions}
\label{sec:supp-physical-model}

\paragraph{Elastic energy.}
To capture the complex anisotropic behavior of real-world materials, we model bulk elasticity with a spatially varying St.~Venant--Kirchhoff (StVK) energy
\begin{equation}
    \Psi(\mathbf{F};\mathbf{p})
    = \frac{1}{2}\,\mathbf{E}:\mathbb{C}(\mathbf{X}):\mathbf{E}
    + \frac{\lambda(\mathbf{X})}{2}\operatorname{tr}(\mathbf{E})^2,
    \label{eq:supp-green-energy}
\end{equation}
where $\mathbf{E} = \tfrac{1}{2}(\mathbf{F}^{\top}\mathbf{F} - \mathbf{I})\in\mathbb{R}^{3\times 3}$ is the Green strain tensor. Here $\mathbb{C}(\mathbf{X}) \in\mathbb {R} ^ {3\times 3\times 3\times 3}$ encodes $6$ positive axial and shear stiffnesses in the object's rest frame, and $\lambda(\mathbf{X})$ is the spatially varying volumetric stiffness. We initialize a uniform isotropic reference with Young's modulus $20$\,kPa and Poisson's ratio $0.3$.

Because most objects in PokeFlex are fabric-covered, we additionally include a uniform tension-only membrane energy over the rest boundary to capture surface stretching,
\begin{equation}
    E_S = \frac{\gamma}{2}\int_{\partial\Omega}\|\mathbf{E}_S^+\|_F^2\,\mathrm{d}A,
\end{equation}
where $\mathbf{E}_S^+$ denotes the positive-semidefinite (tensile) part of the in-plane surface Green strain $\mathbf{E}_S$, initialized at $\gamma^{\mathrm{ref}} = 2{,}000$\,N/m.

\paragraph{Spatial material field.}
To capture spatially heterogeneous materials without overfitting, we define material parameters $\mathbf{p}$ as the material stiffness coefficients in $\mathbb{C}(\mathbf{X})$ and $\lambda(\mathbf{X})$ on $64$ fixed rest-space anchor sites. These are sampled by farthest geodesic distance, independent of the deforming Gaussian kernels. Material fields across the object are smoothly interpolated from anchor points using geodesic distance weights.
We factor coefficients into a shared global scale $g$ and local relative variations at the anchors. A mild quadratic penalty $R(\mathbf{p})$ is applied to the local variations to encourage smoothness.
This allows the object to freely match arbitrary overall stiffness without being pulled toward the $20$\,kPa initialization, while keeping weakly observed regions smooth and close to uniform.

\paragraph{Boundary conditions.}
Modeling pokes and ground contact via explicit contact energies requires large frictional forces, which makes differentiation unstable for inverse optimization. To stabilize boundary conditions and simulation derivatives, we instead drive each quasi-static poke by softly pulling a rest contact patch beneath the indenter toward its prescribed target positions with a stiff quadratic positional penalty. The resulting penalty force directly gives the simulated reaction force $\mathbf{f}_i$ on the probe. For tabletop support, we softly anchor the bottom region beneath the probe footprint to prevent object drift, and apply a unilateral ground penalty across the remaining bottom surface to prevent floor penetration.

\subsection{Inverse Objectives and Material Transfer}
\label{sec:supp-inverse-obj}
Given a set of $N$ observed training pokes, we optimize the material parameters $\mathbf{p}$ by combining deformation tracking, reaction-force matching, and the material smoothness prior $R(\mathbf{p})$ from Sec.~\ref{sec:supp-physical-model}
\begin{equation}
    \mathcal{L}(\mathbf{p})
    = \frac{1}{N}\sum_{i=1}^{N} \big(L_{t,i} + L_{\mathbf{f},i}\big) + R(\mathbf{p}).
    \label{eq:supp-inverse-objective}
\end{equation}
Tracking and force terms are normalized per dataset before combination; prior to spatial optimization, we initialize the global stiffness scale by least-squares matching the reference material's reaction forces to the training measurements.

\paragraph{PokeRTrace.}
On PokeRTrace, we supervise multi-view 2D surface tracks and 3D reaction force vectors. To cancel static mesh--camera registration offsets, we compare each tracked point's 2D pixel displacement from its rest position between the projected simulation and the observed video tracks. The tracking loss $L_{t,i}$ applies a confidence-weighted pseudo-Huber loss to these multi-view 2D displacement errors, while $L_{\mathbf{f},i}$ penalizes the squared error between the simulated reaction force $\mathbf{f}_i$ and the measured 3D force vector.

\paragraph{PokeFlex.}
On PokeFlex, we supervise $512$ persistent 3D surface points (Sec.~\ref{sec:supp-pokeflex-observations}) together with scalar force magnitudes. The tracking loss $L_{t,i}$ measures the confidence-weighted 3D squared position error over these fixed correspondences, down-weighting the occluded region around the probe, while $L_{\mathbf{f},i}$ penalizes the squared error between the simulated force magnitude $\|\mathbf{f}_i\|$ and the measured magnitude.

\paragraph{FEM material transfer.}
To test whether the identified material generalizes beyond our Gaussian subspace, we transfer the fitted continuous fields directly onto a tetrahedral FEM mesh without refitting. For each tetrahedron, we average $\mathbb{C}(\mathbf{X})$ and $\lambda(\mathbf{X})$ at quadrature points, while PokeFlex's uniform membrane stiffness transfers directly to FEM boundary triangles. The FEM simulation runs under the same boundary controls.

\subsection{Subspace Solvers and Optimization}
\label{sec:supp-optimization}

\paragraph{Joint subspace adaptation.}
Given a prescribed control, we jointly optimize the kernel geometry $\mathbf{Z}$ and affine transformations $\mathbf{W}$ by writing the nonnegative physical and boundary energies in the residual least-squares form
\begin{equation}
    E_{\mathrm{phys}}(\mathbf{Z},\mathbf{W}) = \frac{1}{2}\|\mathbf{a}(\mathbf{Z},\mathbf{W})\|_2^2.
\end{equation}
Rather than retaining the potentially indefinite geometric-stiffness terms in the field-level Hessian of Eq.~\eqref{eq:gn-model}, our implementation uses the residual Jacobian $\mathbf{J} = \partial\mathbf{a}/\partial(\mathbf{Z},\mathbf{W})$ to assemble the positive-semidefinite Gauss--Newton matrix $\mathbf{G} = \mathbf{J}^\top\mathbf{J}$ via GPU matrix multiplication. Partitioning the linear system into kernel and affine blocks gives
\begin{equation}
    \begin{bmatrix}
    \mathbf{G}_{ZZ} & \mathbf{G}_{ZW} \\
    \mathbf{G}_{WZ} & \mathbf{G}_{WW}
    \end{bmatrix}
    \begin{bmatrix}
    \Delta\mathbf{Z} \\ \Delta\mathbf{W}
    \end{bmatrix}
    = -
    \begin{bmatrix}
    \mathbf{g}_Z \\ \mathbf{g}_W
    \end{bmatrix},
\end{equation}
where $\mathbf{g}_Z = \nabla_{\mathbf{Z}} E_{\mathrm{phys}}$ and $\mathbf{g}_W = \nabla_{\mathbf{W}} E_{\mathrm{phys}}$. Because the deformation field is linear in $\mathbf{W}$ but nonlinear in $\mathbf{Z}$, we eliminate $\Delta\mathbf{W}$ via the Schur complement to obtain
\begin{equation}
    \begin{aligned}
    (\mathbf{S} + \lambda_{\mathrm{LM}}\mathbf{I})\,\Delta\mathbf{Z}
    &= -\big(\mathbf{g}_Z - \mathbf{G}_{ZW}\mathbf{G}_{WW}^{-1}\mathbf{g}_W\big), \\
    \Delta\mathbf{W}
    &= -\mathbf{G}_{WW}^{-1}\big(\mathbf{g}_W + \mathbf{G}_{WZ}\Delta\mathbf{Z}\big),
    \end{aligned}
\end{equation}
where $\mathbf{S} = \mathbf{G}_{ZZ} - \mathbf{G}_{ZW}\mathbf{G}_{WW}^{-1}\mathbf{G}_{WZ}$ is the Schur complement and $\lambda_{\mathrm{LM}} > 0$ is an adaptive damping factor applied to the nonlinear kernel step. For our subspace sizes ($K \le 64$), we solve this compact Schur-complement system directly by dense Cholesky factorization rather than iterative PCG, reserving Newton--PCG for the frozen-subspace equilibrium solves below.

\paragraph{Subspace equilibrium and adjoint.}
Once the adapted kernel geometry $\mathbf{Z}_i^*$ is fixed for each interaction, both positions and deformation gradients are linear in the affine coordinates $\mathbf{W}_i$.
During inverse material optimization, we warm-start each frozen-subspace equilibrium $\nabla_{\mathbf{W}_i} E_{\mathrm{phys}} = \mathbf{0}$ from the previous accepted step and solve it via line-searched Newton--PCG with exact Hessian--vector products (using mixed precision for forward linear algebra).
We then assemble the exact \texttt{fp64} $12K \times 12K$ Hessian to compute material gradients via Eq.~\eqref{eq:reduced-adjoint}, and optimize the shared material parameters $\mathbf{p}$ with L-BFGS-B.
For the FEM baseline, GPU equilibrium solves from \texttt{libuipc}~\cite{libuipc2026} are refined by sparse CPU Newton steps prior to computing exact sparse adjoint gradients (Sec.~\ref{sec:supp-fem-inverse}).

\subsection{Analytic Derivatives and Rendering}

\paragraph{Weight gradients and affine reproduction.}
To evaluate the exact deformation gradient $\mathbf{F}(\mathbf{X})$ in Eq.~\eqref{eq:deformation-gradient}, we differentiate the normalized skinning weights $\alpha_k(\mathbf{X})$ in Eq.~\eqref{eq:gaussian-pou}. Letting $\mathbf{P}_k = \boldsymbol{\Sigma}_k^{-1}$, $\boldsymbol{\xi}_k = \mathbf{X} - \boldsymbol{\mu}_k$, $\mathbf{g}_k = -\mathbf{P}_k\boldsymbol{\xi}_k$, and $\bar{\mathbf{g}} = \sum_j \alpha_j\mathbf{g}_j$, the spatial weight gradient is
\begin{equation}
    \nabla_{\mathbf{X}}\alpha_k = \alpha_k(\mathbf{g}_k - \bar{\mathbf{g}}).
    \label{eq:supp-weight-gradient}
\end{equation}
Moreover, because the weights form a partition of unity, any global affine motion $\mathbf{y} = \mathbf{A}\mathbf{X} + \mathbf{b}$ is reproduced exactly by setting $\mathbf{B}_k = \mathbf{A} - \mathbf{I}$ and $\mathbf{t}_k = \mathbf{b} + (\mathbf{A} - \mathbf{I})\boldsymbol{\mu}_k$ for every kernel, regardless of kernel positions or shapes.

\paragraph{Parameter derivatives.}
To optimize symmetric positive-definite covariances $\boldsymbol{\Sigma}_k = \exp(\mathbf{H}_k)$ without constraints, we parameterize each $\mathbf{H}_k \in \mathrm{Sym}(3)$ in an orthonormal $6$-vector basis. Given its eigendecomposition $\mathbf{H}_k = \mathbf{Q}\operatorname{diag}(\eta_a)\mathbf{Q}^\top$, the matrix-exponential Fr\'echet derivative is
\begin{equation}
    \begin{aligned}
    \delta\boldsymbol{\Sigma}_k &= \mathbf{Q}\big[\mathbf{D}\odot(\mathbf{Q}^\top\delta\mathbf{H}_k\mathbf{Q})\big]\mathbf{Q}^\top, \\
    D_{ab} &= \frac{e^{\eta_a}-e^{\eta_b}}{\eta_a-\eta_b},
    \end{aligned}
\end{equation}
with limit $D_{ab} = e^{\eta_a}$ when $\eta_a = \eta_b$, yielding precision variation $\delta\mathbf{P}_k = -\mathbf{P}_k\,\delta\boldsymbol{\Sigma}_k\,\mathbf{P}_k$. Writing the unnormalized Gaussian logits as $\ell_k = -\tfrac{1}{2}\boldsymbol{\xi}_k^\top\mathbf{P}_k\boldsymbol{\xi}_k$, first-order parameter variations propagate through the field via the chain rule as
\begin{equation}
    \begin{aligned}
    \delta\ell_k &= \delta\boldsymbol{\mu}_k^\top\mathbf{P}_k\boldsymbol{\xi}_k - \tfrac{1}{2}\boldsymbol{\xi}_k^\top\delta\mathbf{P}_k\boldsymbol{\xi}_k, \\
    \delta\alpha_k &= \alpha_k\Big(\delta\ell_k - \textstyle\sum_j\alpha_j\delta\ell_j\Big), \\
    \delta\mathbf{g}_k &= \mathbf{P}_k\delta\boldsymbol{\mu}_k - \delta\mathbf{P}_k\boldsymbol{\xi}_k, \\
    \delta\bar{\mathbf{g}} &= \textstyle\sum_j(\delta\alpha_j\mathbf{g}_j + \alpha_j\delta\mathbf{g}_j), \\
    \delta(\nabla_{\mathbf{X}}\alpha_k) &= \delta\alpha_k(\mathbf{g}_k - \bar{\mathbf{g}}) + \alpha_k(\delta\mathbf{g}_k - \delta\bar{\mathbf{g}}), \\
    \delta\mathbf{d}_k &= \delta\mathbf{B}_k\boldsymbol{\xi}_k - \mathbf{B}_k\delta\boldsymbol{\mu}_k + \delta\mathbf{t}_k, \\
    \delta\mathbf{y} &= \textstyle\sum_k(\delta\alpha_k\mathbf{d}_k + \alpha_k\delta\mathbf{d}_k), \\
    \delta\mathbf{F} &= \textstyle\sum_k\big[\delta\alpha_k\mathbf{B}_k + \alpha_k\delta\mathbf{B}_k \\
    &\qquad\qquad + \delta\mathbf{d}_k\otimes\nabla_{\mathbf{X}}\alpha_k + \mathbf{d}_k\otimes\delta(\nabla_{\mathbf{X}}\alpha_k)\big].
    \end{aligned}
    \label{eq:supp-field-variation}
\end{equation}
When the kernel geometry $\mathbf{Z}$ is frozen, $\delta\alpha_k = 0$ and $\delta(\nabla_{\mathbf{X}}\alpha_k) = \mathbf{0}$, so $\partial\mathbf{y}/\partial\mathbf{W}$ and $\partial\mathbf{F}/\partial\mathbf{W}$ reduce to fixed linear operators that can be precomputed once.

\paragraph{Rendering.}
Because our deformation field is continuous over the rest domain, it directly drives arbitrary visual assets for rendering. Triangle meshes are deformed by evaluating $\mathbf{y}(\mathbf{X})$ at their rest vertices, while 3D Gaussian splats with rest mean $\mathbf{m}$ and covariance $\mathbf{C}$ are transported to $\mathbf{y}(\mathbf{m})$ and $\mathbf{F}(\mathbf{m})\mathbf{C}\mathbf{F}(\mathbf{m})^\top$ with fixed appearance and opacity. For matched visual comparisons, FEM drives the same display assets via tetrahedral interpolation and cellwise $\mathbf{F}$, and all visualizations use unamplified deformations, matched cameras, and bulk elastic energy density for color mapping.

\section{Data Collection and Processing}
\label{sec:data-collection-pipeline-supplement}

This section details the calibration, tracking, and evaluation splits for PokeRTrace, followed by how we construct persistent surface trajectories and force targets on PokeFlex.

\subsection{Capture Setup and Calibration}
Three Intel RealSense D415 cameras ($640\times 480$, $\sim 9.3$\,Hz) observe a table-mounted object and a fixed fiducial board. A hand-held probe carries a XELA uSPa22 tactile sensor (four three-axis taxels) at the tip and three non-coplanar AprilTags at the handle to resolve pose unambiguously. RGB streams drive surface and probe tracking, while aligned depth is reserved for geometric checks.

To calibrate the system in a common metric frame, we sweep the tagged probe through the workspace, estimate multi-tag poses, and refine the relative camera extrinsics via pose-graph optimization using one reference camera as the world frame. A mobile Polycam scan capturing both the object and the fiducial board is registered to this frame through a similarity transform from the decoded board corners. Removing the table and capping the open bottom boundary yields the closed rest domain used for simulation, with an observed-surface mask separating directly scanned geometry from the completed base.

\subsection{Force and Surface Tracking}
Each take begins with a $45$--$60$\,s unloaded baseline to zero the tactile sensor, followed by pokes at varied positions with approximately $3$\,s quasi-static holds and intervening releases (five pokes per paired take; three for BreadLoaf). Images and tactile readings are timestamped in ROS. Offline, probe poses are refined via multi-view tag reprojection minimization, mapped to the contact face using the calibrated tip offset, and used to transform measured force vectors into world coordinates.

\paragraph{Surface tracking.}
We seed $400$ area-distributed candidate points on the visible reference surface and run online CoTracker3~\cite{karaev2025cotracker3} independently across the three rectified videos. During inverse fitting, candidate tracks are screened per poke and per view for visibility, foreground support, tracker confidence, and forward--backward temporal consistency. Surviving observations receive confidence weights and provide the rest-relative 2D displacement tracks used in Sec.~\ref{sec:supp-inverse-obj}.

\subsection{Objects and Splits}
Table~\ref{tab:supp-objects} summarizes the five PokeRTrace objects and their split assignments. Three objects (BrownSandwich, CheeseBlock, and YellowPuff) have paired, independently recorded takes that share camera calibration and rest geometry: we fit material parameters on one take and evaluate from-rest prediction across all five pokes of the held-out take. Octopus and BreadLoaf each have a single take and evaluate reconstruction and no-refit FEM transfer under the same controls; they are excluded from paired cross-capture averages. The supplementary video additionally visualizes qualitative reconstructions on three further real-world captures (Cow, Kiwi Lying, and Kiwi Sitting) acquired with the same setup.

\begin{table}[t]
    \centering
    \caption{\textbf{PokeRTrace object inventory.} Approximate rest dimensions (cm) and fit/validation take assignments.}
    \label{tab:supp-objects}
    \footnotesize
    \setlength{\tabcolsep}{3.5pt}
    \begin{tabular}{@{}lccc@{}}
    \toprule
    Object & Dimensions (cm) & Fit take & Validation take \\
    \midrule
    BrownSandwich & $10.0\times 9.7\times 6.6$ & 1 & 2 \\
    CheeseBlock & $7.0\times 7.0\times 7.0$ & 1 & 2 \\
    YellowPuff & $11.3\times 10.8\times 7.5$ & 2 & 1 \\
    Octopus & $15.1\times 14.5\times 9.9$ & 1 & --- \\
    BreadLoaf & $10.0\times 6.0\times 8.0$ & 1 & --- \\
    \bottomrule
    \end{tabular}
\end{table}

\subsection{PokeFlex Preprocessing}
\label{sec:supp-pokeflex-observations}
PokeFlex~\cite{obrist2025pokeflex} supplies synchronized multi-view images, per-frame reconstructed meshes, and force records across $34$ pokes on seven selected objects, holding out each object's \emph{press3} for validation. Because per-frame meshes do not share vertex correspondences over time, we first reconstruct persistent trajectories for $512$ fixed rest-surface points (stored via reference barycentric coordinates) before running any inverse material fit.

\paragraph{Trajectory reconstruction.}
We track the $512$ reference points across four cameras and filter observations by visibility, foreground support, and forward--backward consistency. For each frame, we fit a fixed $K=32$ Gaussian deformation field (optimizing affine coordinates only, without probe or force inputs) that balances point-to-plane mesh agreement, multi-view reprojection, a weak elastic prior, temporal smoothness, and unilateral ground contact. The resulting field smoothly transports all $512$ surface points across frames, with per-point fitting confidences scaling with multi-view support. This offline trajectory reconstruction is computed once and shared across all compared inverse methods, while \emph{press3} remains excluded from material fitting.

\paragraph{Force alignment.}
We associate peak-frame forces from the recorded probe sequence and subtract a per-component baseline estimated from the initial unloaded frames of training pokes only. Because a verified common 3D force-vector frame is unavailable across objects, PokeFlex material fitting and evaluation use scalar force magnitudes.

\section{Additional Experimental Results}
\label{sec:supp-results}

This section specifies our shared comparison protocol and evaluation metrics, followed by matched-material representation studies, complete per-object prediction and transfer results, and single-capture reconstructions.

\subsection{Evaluation Protocol and Metrics}
All reduced methods share the same $20{,}000$ volume samples, $64$ material anchors, boundary controls, observation losses, regularization, and nominal $40$\,s material-fit budget, using $12K$ affine coordinates ($K=64$ on paired PokeRTrace; $K=32$ on PokeFlex). Fixed Gaussian uses the same initial kernels but skips per-poke adaptation; Simplicits~\cite{modi2024simplicits} and FreeForm~\cite{xiang2026freeform} supply their rest-domain neural and mesh-free eigenmode bases into the same equilibrium and inverse pipeline, isolating the effect of the deformation representation. Independently fitted FEM uses the common tetrahedral mesh, material parameterization, and observations.

\paragraph{Observation errors.}
PokeRTrace reports unweighted RMS rest-relative 2D projection error in pixels; PokeFlex reports unweighted RMS 3D Euclidean error over the $512$ persistent surface points in millimeters. Absolute force error is the mean of $e_i = |\|\mathbf{f}_i\| - \|\hat{\mathbf{f}}_i\||$ in newtons. On PokeRTrace, relative force error is $100\sum_i e_i/\sum_i\|\hat{\mathbf{f}}_i\|$, pooling validation pokes within each object or across the entire dataset. On PokeFlex, we compute $100e_i/\|\hat{\mathbf{f}}_i\|$ for each object's held-out poke and average these percentages with equal object weights.

\paragraph{Native--FEM discrepancies.}
To measure cross-discretization consistency, both the native method and FEM independently solve from rest under identical fitted materials and controls. We evaluate nodal displacement RMS $\Delta x$ and volume-weighted deformation-gradient RMS $\Delta F$ as
\begin{equation}
    \begin{aligned}
    \Delta x &= \sqrt{\frac{1}{N_v}\sum_{a=1}^{N_v} \|\mathbf{y}(\mathbf{X}_a) - \mathbf{x}_a^{\mathrm{FEM}}\|^2}, \\
    \Delta F &= \sqrt{\sum_{s=1}^{S} \hat{v}_s \|\mathbf{F}(\mathbf{X}_s) - \mathbf{F}^{\mathrm{FEM}}(\mathbf{X}_s)\|_F^2},
    \end{aligned}
\end{equation}
with normalized volume weights $\sum_s \hat{v}_s = 1$.

\subsection{Fixed-Material Subspace Accuracy}
To isolate representation accuracy from material fitting, Table~\ref{tab:supp-representation} compares equilibrium states under the identical unscaled reference material ($20$\,kPa, $\nu=0.3$) against the common FEM discretization across all seven PokeFlex objects. Ours achieves the lowest $\Delta F$ on all seven objects and the lowest $\Delta x$ on six (FreeForm is slightly closer in displacement and reaction magnitude on PlushDice). Across objects, Ours reduces the mean reaction-magnitude gap relative to FEM to $24.37$\,N, compared with $36.92$--$115.87$\,N for the fixed bases.

\begin{table*}[t]
\centering
\scriptsize
\setlength{\tabcolsep}{2.4pt}
\caption{\textbf{Fixed-material subspace accuracy on PokeFlex.} Displacement RMS ($\Delta x$, mm), deformation-gradient RMS ($\Delta F$), and reaction-magnitude gap ($\Delta f$, N) relative to the common FEM equilibrium under the identical unscaled reference material and controls. Values average all recorded pokes per object; bold marks the lowest discrepancy per row.}
\label{tab:supp-representation}
\begin{tabular}{@{}lrrrrrrrrrrrr@{}}
\toprule
& \multicolumn{3}{c}{Ours} & \multicolumn{3}{c}{Fixed} & \multicolumn{3}{c}{Simplicits} & \multicolumn{3}{c}{FreeForm} \\
\cmidrule(lr){2-4}\cmidrule(lr){5-7}\cmidrule(lr){8-10}\cmidrule(l){11-13}
Object & $\Delta x$ & $\Delta F$ & $\Delta f$ & $\Delta x$ & $\Delta F$ & $\Delta f$ & $\Delta x$ & $\Delta F$ & $\Delta f$ & $\Delta x$ & $\Delta F$ & $\Delta f$ \\
\midrule
Pillow & \textbf{3.59} & \textbf{0.115} & \textbf{24.92} & 11.22 & 0.220 & 236.71 & 10.24 & 0.234 & 188.30 & 5.94 & 0.165 & 107.58 \\
Cylinder & \textbf{5.06} & \textbf{0.263} & \textbf{14.95} & 10.23 & 0.438 & 114.68 & 6.74 & 0.358 & 50.74 & 5.83 & 0.310 & 36.46 \\
PlushDice & 4.59 & \textbf{0.121} & 20.20 & 7.82 & 0.216 & 50.55 & 5.13 & 0.169 & 15.21 & \textbf{4.14} & 0.152 & \textbf{6.24} \\
PlushTurtle & \textbf{7.14} & \textbf{0.245} & \textbf{54.82} & 14.80 & 0.383 & 172.95 & 13.84 & 0.420 & 170.17 & 8.41 & 0.288 & 56.63 \\
Beanbag & \textbf{1.33} & \textbf{0.139} & 29.28 & 6.15 & 0.277 & 115.48 & 6.43 & 0.280 & 88.05 & 2.91 & 0.180 & \textbf{23.79} \\
MemoryFoam & \textbf{1.17} & \textbf{0.130} & \textbf{2.69} & 3.47 & 0.248 & 25.36 & 2.99 & 0.212 & 9.74 & 1.63 & 0.164 & 5.08 \\
Sponge & \textbf{1.63} & \textbf{0.167} & 23.75 & 8.60 & 0.347 & 95.36 & 8.16 & 0.334 & 54.02 & 3.12 & 0.217 & \textbf{22.66} \\
\midrule
\textbf{Mean} & \textbf{3.50} & \textbf{0.169} & \textbf{24.37} & 8.90 & 0.304 & 115.87 & 7.65 & 0.287 & 82.32 & 4.57 & 0.211 & 36.92 \\
\bottomrule
\end{tabular}
\end{table*}

\subsection{Jacobian Consistency in Neural Skinning}
\label{sec:supp-vid2sim-physics}
Vid2Sim~\cite{chen2025vid2sim} predicts skinning weights and deformation Jacobians with separate networks. To test this design under direct physics-based adaptation (Sec.~\ref{sec:experiments-subspace}, distinct from the video-prediction benchmark in Sec.~\ref{sec:supp-dynamics}), we adapt Vid2Sim's pretrained skinning and Jacobian networks on the fixed-material Cylinder \emph{press1} task using our elastic energy and boundary controls without an explicit compatibility penalty.

\begin{figure}[t]
    \centering
    \includegraphics[width=\columnwidth]{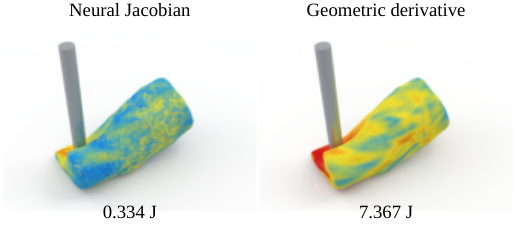}
    \caption{\textbf{Identical deformation evaluated by two Jacobian operators.} Adapted Vid2Sim skinning geometry on Cylinder \emph{press1} colored by bulk energy density using its neural Jacobian ($0.334$\,J) versus the exact spatial derivative of its skinning field ($7.367$\,J) on a shared scale.}
    \label{fig:supp-neural-energy}
\end{figure}

As shown in Fig.~\ref{fig:supp-neural-energy} and Table~\ref{tab:supp-vid2sim-physics}, the two networks diverge during optimization: the energy evaluated by the neural Jacobian drops from $2.772$\,J to $0.334$\,J, while the true elastic energy from the exact spatial derivative of the skinning field rises from $3.028$\,J to $7.367$\,J ($22.0\times$ higher). Relative $\mathbf{F}$ mismatch increases from $5.18\%$ to $23.85\%$, and the predicted reaction force collapses to $9.87$\,N (vs.~$83.38$\,N in FEM). This experiment shows that unconstrained Jacobian prediction can reduce the surrogate energy while increasing the elastic energy of the actual deformation; our analytic differentiation avoids this inconsistency by construction (Sec.~\ref{sec:supp-method}).

\begin{table}[t]
    \centering
    \footnotesize
    \setlength{\tabcolsep}{3.5pt}
    \caption{\textbf{Jacobian consistency under physics adaptation (Vid2Sim).} Evaluated at identical geometry and fixed material; FEM reference reaction is $83.38$\,N.}
    \label{tab:supp-vid2sim-physics}
    \begin{tabular}{@{}lrr@{}}
    \toprule
    Quantity & Before adaptation & After adaptation\\
    \midrule
    Relative $F$ mismatch (\%) & 5.18 & 23.85\\
    Neural-gradient bulk energy (J) & 2.772 & 0.334\\
    Geometric-gradient bulk energy (J) & 3.028 & 7.367\\
    Displacement RMS to FEM (mm) & 7.48 & 11.74\\
    $F$ RMS to FEM & 0.472 & 0.559\\
    Reaction magnitude (N) & 141.02 & 9.87\\
    \bottomrule
    \end{tabular}
\end{table}

\subsection{Per-Object Prediction and Material Transfer}
Table~\ref{tab:supp-complete} expands the main-paper averages per object. Across the three paired PokeRTrace objects, Ours achieves the lowest native tracking error and lowest FEM-replay force error among all reduced methods, closely matching independently fitted FEM (FEM remains slightly lower in native tracking on YellowPuff, $5.13$ vs.~$5.58$\,px, and in replay force on BrownSandwich, $4.91\%$ vs.~$6.42\%$).

\begin{figure*}[t]
 \centering
 \includegraphics[width=\textwidth]{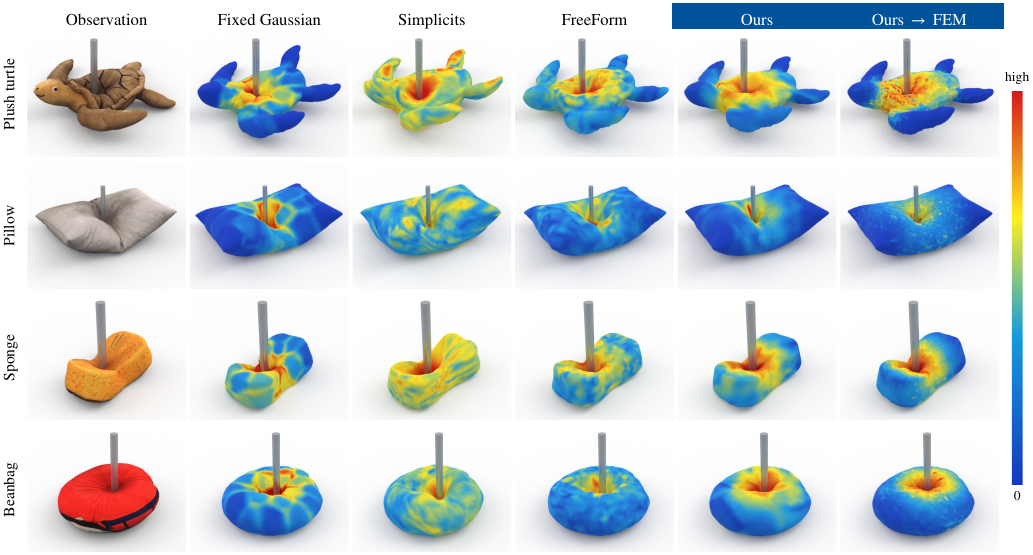}
 \caption{\textbf{Held-out PokeFlex predictions.} Each row shows \emph{press3}, excluded from material fitting. Methods predict from rest under the prescribed probe control using their identified materials; the final column replays Ours' material in FEM without refitting. Colors show bulk elastic energy density (Pa) on a shared per-object logarithmic scale (blue zero, red maximum; $1\times$ deformation).}
 \label{fig:supp-pokeflex}
\end{figure*}

PokeFlex highlights the distinction between native fitting accuracy and transferable material estimation. Fixed bases often achieve low native force errors by letting material parameters compensate for subspace bias, only to degrade sharply under FEM replay: Fixed Gaussian's force error jumps from $4.41\%$ to $38.71\%$ on Cylinder and from $13.46\%$ to $59.56\%$ on Beanbag, while FreeForm jumps from $0.33\%$ to $35.64\%$ on Pillow. By adapting the subspace to localized contact, Ours attains the lowest native--FEM discrepancies ($\Delta x$ and $\Delta F$) and lowest replay force error on six of seven objects (FreeForm remains competitive with slightly lower mean replay tracking error). Figure~\ref{fig:supp-pokeflex} visualizes these held-out predictions and their same-material FEM replays.

\begin{table*}[t]
\centering
\footnotesize
\setlength{\tabcolsep}{3.5pt}
\caption{\textbf{Complete prediction and transfer results.} Native and FEM replay use identical identified material parameters. Force (N) is absolute error in reaction magnitude; $\Delta F$ is volume-weighted deformation-gradient discrepancy. Bold marks the best reduced method per object; Cylinder denotes 3dPrintedCylinder\_T6.}
\label{tab:supp-complete}
\begin{tabular}{@{}llrrrrrrrr@{}}
\toprule
& & \multicolumn{3}{c}{Native} & \multicolumn{3}{c}{FEM replay} & \multicolumn{2}{c}{Native--FEM} \\
\cmidrule(lr){3-5}\cmidrule(lr){6-8}\cmidrule(l){9-10}
Object & Method & Track & Force (\%) & Force (N) & Track & Force (\%) & Force (N) & $\Delta x$ (mm) & $\Delta F$ \\
\midrule
\multicolumn{10}{l}{\textit{PokeRTrace: track in pixels; five validation presses per object}} \\
BrownSandwich & Ours & \textbf{2.19} & \textbf{7.27} & 0.07 & \textbf{2.12} & \textbf{6.42} & 0.06 & \textbf{0.49} & \textbf{0.088} \\
 & Fixed & 2.75 & 9.02 & 0.08 & 2.20 & 52.73 & 0.49 & 1.79 & 0.164 \\
 & Simplicits & 2.63 & 12.39 & 0.12 & 2.29 & 38.39 & 0.36 & 1.19 & 0.117 \\
 & FreeForm & 2.71 & 20.67 & 0.19 & 2.28 & 20.43 & 0.19 & 1.43 & 0.122 \\
 & FEM & 2.26 & 4.91 & 0.05 & 2.26 & 4.91 & 0.05 & 0.00 & 0.000 \\
\addlinespace[2.5pt]
CheeseBlock & Ours & \textbf{3.03} & \textbf{7.00} & 0.06 & \textbf{2.97} & \textbf{8.66} & 0.07 & \textbf{0.69} & \textbf{0.140} \\
 & Fixed & 3.85 & 12.32 & 0.10 & 3.22 & 36.46 & 0.30 & 1.85 & 0.215 \\
 & Simplicits & 4.26 & 28.89 & 0.24 & 3.46 & 44.76 & 0.37 & 1.67 & 0.183 \\
 & FreeForm & 4.32 & 31.84 & 0.26 & 3.56 & 45.74 & 0.37 & 1.53 & 0.177 \\
 & FEM & 4.44 & 23.80 & 0.19 & 4.44 & 23.80 & 0.19 & 0.00 & 0.000 \\
\addlinespace[2.5pt]
YellowPuff & Ours & \textbf{5.58} & 24.49 & 0.07 & 5.47 & \textbf{15.29} & 0.05 & \textbf{1.89} & \textbf{0.214} \\
 & Fixed & 6.81 & 36.16 & 0.11 & 5.17 & 58.29 & 0.18 & 4.12 & 0.317 \\
 & Simplicits & 5.88 & \textbf{19.67} & 0.06 & 5.08 & 37.65 & 0.12 & 3.12 & 0.258 \\
 & FreeForm & 6.07 & 29.04 & 0.09 & \textbf{5.04} & 37.59 & 0.12 & 2.59 & 0.245 \\
 & FEM & 5.13 & 12.44 & 0.04 & 5.13 & 12.44 & 0.04 & 0.00 & 0.000 \\
\midrule
\multicolumn{10}{l}{\textit{PokeFlex: track in millimeters; held-out press3 per object}} \\
Cylinder & Ours & \textbf{18.52} & 11.90 & 10.99 & 18.13 & \textbf{14.82} & 13.69 & \textbf{3.92} & \textbf{0.241} \\
 & Fixed & 20.22 & 4.41 & 4.08 & \textbf{17.99} & 38.71 & 35.76 & 7.45 & 0.373 \\
 & Simplicits & 19.62 & \textbf{1.71} & 1.58 & 18.51 & 24.83 & 22.93 & 5.46 & 0.286 \\
 & FreeForm & 19.47 & 2.93 & 2.70 & 18.48 & 22.02 & 20.34 & 4.72 & 0.265 \\
 & FEM & 22.95 & 1.17 & 1.08 & 22.95 & 1.17 & 1.08 & 0.00 & 0.000 \\
\addlinespace[2.5pt]
Beanbag & Ours & \textbf{14.19} & 31.13 & 29.61 & 14.07 & \textbf{30.08} & 28.61 & \textbf{2.52} & \textbf{0.167} \\
 & Fixed & 15.49 & \textbf{13.46} & 12.80 & \textbf{13.10} & 59.56 & 56.65 & 7.92 & 0.398 \\
 & Simplicits & 14.27 & 53.07 & 50.47 & 14.79 & 72.15 & 68.62 & 11.05 & 0.419 \\
 & FreeForm & 14.67 & 52.37 & 49.81 & 14.30 & 57.67 & 54.85 & 5.76 & 0.265 \\
 & FEM & 15.77 & 48.67 & 46.29 & 15.77 & 48.67 & 46.29 & 0.00 & 0.000 \\
\addlinespace[2.5pt]
MemoryFoam & Ours & \textbf{6.05} & \textbf{6.25} & 0.65 & \textbf{6.65} & \textbf{7.99} & 0.83 & \textbf{3.19} & \textbf{0.305} \\
 & Fixed & 8.51 & 6.28 & 0.66 & 7.18 & 54.77 & 5.71 & 5.04 & 0.469 \\
 & Simplicits & 7.57 & 6.33 & 0.66 & 8.01 & 40.49 & 4.22 & 6.41 & 0.464 \\
 & FreeForm & 8.82 & 6.91 & 0.72 & 7.56 & 35.51 & 3.70 & 4.53 & 0.367 \\
 & FEM & 8.09 & 10.93 & 1.14 & 8.09 & 10.93 & 1.14 & 0.00 & 0.000 \\
\addlinespace[2.5pt]
Pillow & Ours & 25.74 & 16.83 & 6.11 & 25.92 & \textbf{29.02} & 10.53 & \textbf{2.95} & \textbf{0.187} \\
 & Fixed & 29.19 & 19.73 & 7.16 & 27.10 & 59.59 & 21.62 & 9.65 & 0.296 \\
 & Simplicits & \textbf{24.41} & 8.85 & 3.21 & 26.09 & 58.48 & 21.21 & 15.93 & 0.383 \\
 & FreeForm & 24.59 & \textbf{0.33} & 0.12 & \textbf{23.85} & 35.64 & 12.93 & 5.29 & 0.203 \\
 & FEM & 27.13 & 30.41 & 11.03 & 27.13 & 30.41 & 11.03 & 0.00 & 0.000 \\
\addlinespace[2.5pt]
PlushDice & Ours & 15.47 & 7.33 & 0.89 & 15.59 & \textbf{18.96} & 2.30 & \textbf{4.88} & \textbf{0.236} \\
 & Fixed & 17.15 & 3.59 & 0.44 & 17.97 & 51.62 & 6.26 & 15.40 & 0.426 \\
 & Simplicits & 15.73 & \textbf{2.10} & 0.26 & 16.53 & 24.90 & 3.02 & 11.37 & 0.337 \\
 & FreeForm & \textbf{15.22} & 2.53 & 0.31 & \textbf{15.29} & 22.08 & 2.68 & 7.07 & 0.263 \\
 & FEM & 19.78 & 15.12 & 1.83 & 19.78 & 15.12 & 1.83 & 0.00 & 0.000 \\
\addlinespace[2.5pt]
PlushTurtle & Ours & \textbf{15.60} & \textbf{12.79} & 10.17 & \textbf{16.24} & \textbf{22.49} & 17.88 & \textbf{4.43} & \textbf{0.278} \\
 & Fixed & 25.41 & 19.69 & 15.66 & 20.36 & 59.14 & 47.03 & 17.20 & 0.600 \\
 & Simplicits & 22.46 & 20.25 & 16.10 & 17.33 & 54.04 & 42.98 & 15.32 & 0.486 \\
 & FreeForm & 17.87 & 24.43 & 19.43 & 16.89 & 36.58 & 29.09 & 5.50 & 0.323 \\
 & FEM & 19.48 & 22.49 & 17.88 & 19.48 & 22.49 & 17.88 & 0.00 & 0.000 \\
\addlinespace[2.5pt]
Sponge & Ours & \textbf{12.71} & 9.20 & 7.39 & 12.88 & 19.62 & 15.77 & 5.44 & 0.332 \\
 & Fixed & 16.60 & \textbf{2.77} & 2.23 & 13.78 & 37.63 & 30.24 & 9.48 & 0.545 \\
 & Simplicits & 16.30 & 3.73 & 3.00 & \textbf{12.69} & 30.79 & 24.74 & 9.21 & 0.419 \\
 & FreeForm & 12.72 & 7.71 & 6.20 & 12.89 & \textbf{12.38} & 9.95 & \textbf{4.09} & \textbf{0.256} \\
 & FEM & 14.78 & 4.24 & 3.40 & 14.78 & 4.24 & 3.40 & 0.00 & 0.000 \\
\bottomrule
\end{tabular}
\end{table*}

\subsection{Single-Capture Reconstruction and Transfer}
\label{sec:supp-single-capture}
\begin{figure*}[t]
 \centering
 \includegraphics[width=0.84\textwidth]{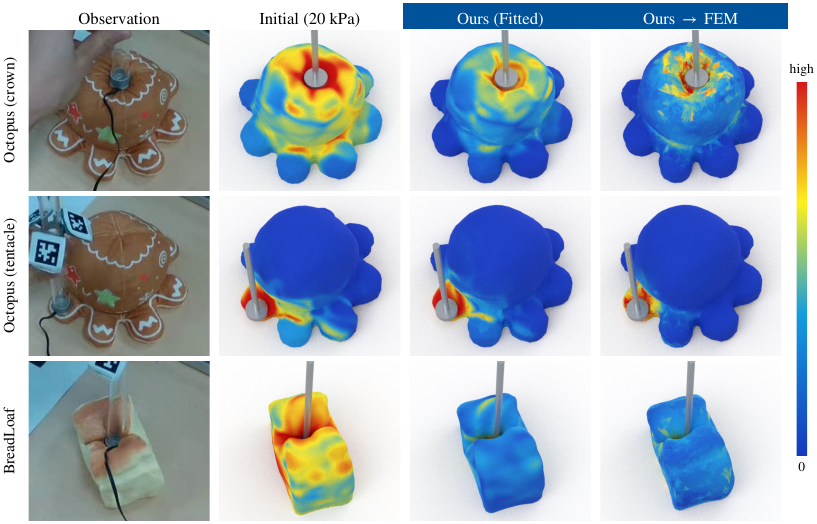}
 \caption{\textbf{Single-capture fitting on Octopus and BreadLoaf.} Observation, unscaled $20$\,kPa initialization, fitted native simulation, and no-refit FEM replay (all displayed pokes participate in fitting). Fitting localizes strain near Octopus's crown and tentacle contacts and captures BreadLoaf's compression, though Octopus retains a transferred force gap ($0.370$\,N). Colors use a shared per-object energy scale ($1\times$ deformation).}
 \label{fig:supp-single-capture}
\end{figure*}

To demonstrate geometric generality beyond the paired objects, Fig.~\ref{fig:supp-single-capture} shows single-take reconstruction and no-refit FEM transfer on Octopus (five pokes) and BreadLoaf (three pokes), where all pokes participate in fitting (excluded from paired-capture averages). On BreadLoaf ($40$\,s fit), tracking and force-magnitude errors are $8.69$\,px and $0.027$\,N natively, and $7.90$\,px and $0.020$\,N under FEM replay. On the more intricate Octopus geometry (refined with a $10\times$ force weight over $344.6$\,s), native errors reach $2.10$\,px and $0.048$\,N; while the deformed shape transfers cleanly to FEM ($2.67$\,px), a noticeable reaction-force gap remains ($0.370$\,N), reflecting the difficulty of complex multi-part contact.

\clearpage\clearpage

\section{Ablations and Mechanism Analysis}
\label{sec:supp-analysis}

This section analyzes four key aspects of our formulation: subspace kernel capacity and forward runtime, FEM equilibrium stationarity and inverse optimization speed, mesh-resolution sensitivity, and the approximation introduced by freezing kernel geometry during material fitting.

\subsection{Subspace Capacity and Forward Runtime}
\label{sec:supp-capacity}
\begin{figure*}[t]
 \centering
 \includegraphics[width=\textwidth]{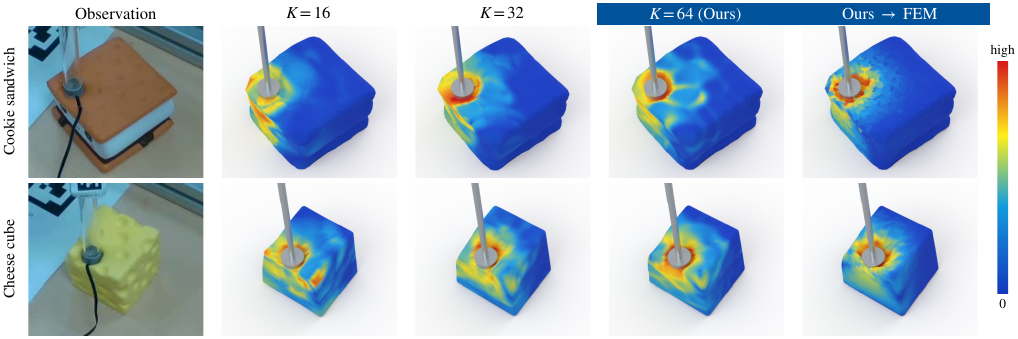}
 \caption{\textbf{Kernel capacity on PokeRTrace.} BrownSandwich (Cookie sandwich) and CheeseBlock (Cheese cube) under identical observations and $64$ material anchors across $K$; the final column replays the $K=64$ material in FEM without refitting. Increasing capacity resolves sharper localized contact and energy density (shared per-object scale, blue zero, $1\times$ deformation).}
 \label{fig:supp-capacity}
\end{figure*}

To examine the tradeoff between subspace expressiveness and computational cost, we vary only the Gaussian kernel count $K \in \{16, 32, 64\}$ on paired PokeRTrace while keeping the $64$ material anchors, observations, and fitting budget fixed. As shown in Table~\ref{tab:supp-capacity} and Fig.~\ref{fig:supp-capacity}, fewer kernels solve faster but over-smooth localized indentation, degrading material transfer: FEM-replay force error drops from $59.22\%$ at $K=16$ to $33.94\%$ at $K=32$ and $8.63\%$ at $K=64$, motivating $K=64$ on PokeRTrace.

\begin{table}[t]
\centering
\footnotesize
\setlength{\tabcolsep}{5pt}
\caption{\textbf{Capacity--cost tradeoff on PokeRTrace.} Three paired objects ($64$ material anchors): mean tracking and forward time, pooled relative force error. Accuracy is measured after no-refit FEM replay; forward time excludes basis construction and fitting.}
\label{tab:supp-capacity}
\begin{tabular}{@{}rrrr@{}}
\toprule
$K$ & Replay track (px) & Replay force (\%) & Forward (s)\\
\midrule
16 & 4.58 & 59.22 & \textbf{0.78}\\
32 & 4.16 & 33.94 & 1.95\\
64 & \textbf{3.52} & \textbf{8.63} & 5.65\\
\bottomrule
\end{tabular}
\end{table}

Across the $110$ cold, rest-started validation solves to a $10^{-7}$\,N residual target, Ours ($K=32$) averages $0.99$\,s versus $5.85$\,s for FEM on PokeFlex (where five of seven objects require CPU Newton refinement), whereas GPU FEM meets that tolerance directly on PokeRTrace ($1.45$\,s vs.~$5.46$\,s for Ours at $K=64$). Our efficiency gain therefore comes from warm-started equilibrium solves and compact $12K$ adjoints during repeated inverse fitting rather than every cold forward solve.

\subsection{FEM Stationarity and Inverse Speed}
\label{sec:supp-fem-inverse}
A visually plausible equilibrium state does not guarantee an accurate adjoint material gradient. Writing the equilibrium sensitivity as $\mathbf{S} = -\mathbf{H}^{-1}\mathbf{B}$, where $\mathbf{H} = \partial\mathbf{r}/\partial\boldsymbol{\Theta}$ and $\mathbf{B} = \partial\mathbf{r}/\partial\mathbf{p}$, a nonzero equilibrium residual $\mathbf{r}$ implies a missing Newton step $-\mathbf{H}^{-1}\mathbf{r}$ whose perturbations $(\delta\mathbf{H}, \delta\mathbf{B})$ shift the sensitivity by
\begin{equation}
 \delta\mathbf{S} \simeq
 \mathbf{H}^{-1}(\delta\mathbf{H})\mathbf{H}^{-1}\mathbf{B}
 - \mathbf{H}^{-1}\delta\mathbf{B}.
 \label{eq:supp-sensitivity-perturbation}
\end{equation}
Solving the adjoint linear system accurately therefore cannot repair an under-converged equilibrium linearization.

On Cylinder \emph{press1}, the native GPU FEM state differs from exact CPU refinement by only $0.25$\,mm surface RMS and $0.0075\%$ elastic energy, and both achieve $\sim 3\times 10^{-14}$ relative adjoint residual; yet at its residual ($\|\mathbf{r}\|_\infty = 4.50\times 10^{-2}$\,N), the directional material derivative still has $11.27\%$ error relative to centered finite differences. Four sparse CPU Newton corrections tighten the residual to $3.78\times 10^{-7}$\,N and reduce this derivative error below $0.001\%$.

\paragraph{Time to a common FEM objective.}
On the four-poke Cylinder training task (Fig.~\ref{fig:experiments-fem-sensitivity}), our first accepted reduced update aligns closely with the negative refined-FEM gradient (cosine $0.9458$) and lowers the cold full-order FEM objective from $0.12117$ to $0.11868$. Quantifying the trajectory in Fig.~\ref{fig:experiments-fem-sensitivity} at discrete $45$--$90$\,s cutoffs, Table~\ref{tab:supp-time-target} compares elapsed material-fit time against the earliest direct FEM+refine iterate reaching the same cold full-order objective, giving a $25.2\times$--$28.5\times$ speedup within $45$--$60$\,s and $19.5\times$ at $89.6$\,s (direct FEM reaches $0.02985$ at $2383.3$\,s). As with the $40$\,s fit budget, reported fit times measure the material-optimization loop in fixed pre-adapted subspaces, excluding one-time initialization, per-frame subspace pre-adaptation, and offline FEM replay scoring.

\begin{table}[t]
    \centering
    \footnotesize
    \setlength{\tabcolsep}{4pt}
    \caption{\textbf{Time to a common FEM objective on Cylinder.} Reduced checkpoints at $45,60,75,90$\,s fit cutoffs are replayed cold in refined FEM and matched against direct FEM+refine.}
    \label{tab:supp-time-target}
    \begin{tabular}{@{}rrrr@{}}
    \toprule
    FEM objective & Ours fit (s) & FEM+refine (s) & Ratio\\
    \midrule
    0.04778 & 44.73 & 1275.11 & $28.5\times$\\
    0.03958 & 59.80 & 1505.68 & $25.2\times$\\
    0.03802 & 74.49 & 1632.43 & $21.9\times$\\
    0.03526 & 89.56 & 1741.95 & $19.5\times$\\
    \bottomrule
    \end{tabular}
\end{table}

\subsection{FEM Mesh Resolution Study}
\label{sec:supp-mesh-res}
To assess discretization sensitivity at fixed identified material, we apply one conforming $1$-to-$8$ tetrahedral subdivision. On YellowPuff (\emph{take1/press2}), refining from $21.6$k to $173.1$k tetrahedra shifts tracking from $5.53$ to $5.89$\,px and force error from $8.05\%$ to $6.71\%$ ($1.19$\,mm RMS solution difference), while increasing solve time from $1.11$ to $94.42$\,s. On Cylinder (\emph{press3}), refining from $27.1$k to $217.0$k tetrahedra keeps tracking nearly unchanged ($18.13$ to $18.23$\,mm; $1.82$\,mm RMS difference) but shifts force error from $14.82\%$ to $29.23\%$, with solve time rising from $4.18$ to $165.51$\,s. Reaction forces thus remain sensitive to mesh resolution even when surface shapes change little, motivating our use of a single shared medium mesh for fair comparisons.

\subsection{Effect of Freezing Kernel Geometry}
\label{sec:supp-freezing}
During material optimization, we freeze each frame's adapted kernel geometry $\mathbf{Z}_i^*$ so the reduced adjoint differentiates the frozen-subspace equilibrium rather than a continuously re-adapted joint equilibrium. Around a smooth local joint minimum $(\mathbf{Z}_0,\mathbf{W}_0,\mathbf{p}_0)$ with Hessian blocks $\mathbf{H}_{ZZ},\mathbf{H}_{ZW},\mathbf{H}_{WW}$ and cross-derivatives $\mathbf{B}_Z = E_{Zp}, \mathbf{B}_W = E_{Wp}$ (assuming $\mathbf{H}_{WW}$ is nonsingular), define
\begin{equation}
    \begin{aligned}
    \mathbf{S} &= \mathbf{H}_{ZZ} - \mathbf{H}_{ZW}\mathbf{H}_{WW}^{-1}\mathbf{H}_{WZ}, \\
    \mathbf{Q} &= \mathbf{B}_Z - \mathbf{H}_{ZW}\mathbf{H}_{WW}^{-1}\mathbf{B}_W.
    \end{aligned}
\end{equation}
When the Schur complement $\mathbf{S}$ is nonsingular, full re-adaptation yields $\mathrm{d}\mathbf{Z}/\mathrm{d}\mathbf{p} = -\mathbf{S}^{-1}\mathbf{Q}$, whereas freezing sets this term to zero. For any smooth output $\mathbf{o}(\mathbf{Z},\mathbf{W},\mathbf{p})$ with partial Jacobians $\mathbf{J}_Z$ and $\mathbf{J}_W$, the sensitivity difference is
\begin{equation}
    \begin{aligned}
    \frac{\mathrm{d}\mathbf{o}_{\mathrm{adaptive}}}{\mathrm{d}\mathbf{p}}
    &- \frac{\mathrm{d}\mathbf{o}_{\mathrm{frozen}}}{\mathrm{d}\mathbf{p}} \\
    &= -\big(\mathbf{J}_Z - \mathbf{J}_W\mathbf{H}_{WW}^{-1}\mathbf{H}_{WZ}\big)\mathbf{S}^{-1}\mathbf{Q},
    \end{aligned}
    \label{eq:supp-freeze-output}
\end{equation}
whereas the excess physical energy incurred by freezing after a material perturbation $\delta\mathbf{p}$ is second order,
\begin{equation}
    \begin{aligned}
    E_{\mathrm{frozen}} - E_{\mathrm{adaptive}}
    &= \frac{1}{2}\,\delta\mathbf{p}^\top\mathbf{Q}^\top\mathbf{S}^{-1}\mathbf{Q}\,\delta\mathbf{p} \\
    &\quad + o(\|\delta\mathbf{p}\|^2).
    \end{aligned}
\end{equation}
Locally, freezing thus incurs a second-order energy overhead while allowing a first-order sensitivity shift.

\paragraph{Post-freezing relaxation.}
To measure this effect empirically, we unfreeze the saved PokeFlex \emph{press1} equilibria and allow up to $24$ warm joint updates at fixed material (Table~\ref{tab:supp-freeze}). Surface displacements shift by $0.21$--$0.70$\,mm at the reference material and $0.65$--$3.50$\,mm at the identified material (with energy dropping up to $23.07\%$), confirming measurable residual kernel freedom even as the frozen models transfer accurately to FEM.

\begin{table}[t]
    \centering
    \footnotesize
    \setlength{\tabcolsep}{3.5pt}
    \caption{\textbf{Warm joint relaxation after freezing.} Energy reduction and surface RMS change on PokeFlex \emph{press1} from cold frozen equilibria ($\le 24$ joint steps, material fixed).}
    \label{tab:supp-freeze}
    \begin{tabular}{@{}lrrrr@{}}
    \toprule
    & \multicolumn{2}{c}{Reference material} & \multicolumn{2}{c}{Identified material}\\
    \cmidrule(lr){2-3}\cmidrule(l){4-5}
    Object & Energy (\%) & RMS (mm) & Energy (\%) & RMS (mm)\\
    \midrule
    Pillow & 2.44 & 0.49 & 11.58 & 1.99\\
    Cylinder & 4.29 & 0.66 & 14.91 & 2.74\\
    PlushDice & 2.30 & 0.67 & 3.97 & 0.65\\
    PlushTurtle & 1.73 & 0.70 & 10.53 & 1.86\\
    Beanbag & 2.22 & 0.69 & 23.07 & 1.96\\
    MemoryFoam & 0.76 & 0.21 & 13.07 & 1.07\\
    Sponge & 1.83 & 0.64 & 16.78 & 3.50\\
    \bottomrule
    \end{tabular}
\end{table}

\section{Dynamic Simulation and Video Prediction}
\label{sec:supp-dynamics}
To demonstrate that the same Gaussian affine deformation field extends naturally beyond quasi-static indentation, we apply it to dynamic simulation and image-supervised video prediction on the Vid2Sim~\cite{chen2025vid2sim} benchmark (complementing the fixed-material Jacobian comparison in Sec.~\ref{sec:supp-vid2sim-physics}).

\subsection{Time Integration and Temporal Adjoint}
With time step $h$, sampled positions $\mathbf{y}_s^n$, velocities $\mathbf{v}_s^n$, and masses $m_s$, backward Euler minimizes
\begin{equation}
 \begin{aligned}
 E_{n+1}(\boldsymbol{\Theta})
 &= \frac{1}{2h^2}\sum_s m_s
 \|\mathbf{y}(\mathbf{X}_s;\boldsymbol{\Theta})-\hat{\mathbf{y}}_s\|^2 \\
 &\quad + E_{\mathrm{elastic}}(\boldsymbol{\Theta};\mathbf{p})
 + E_{\mathrm{contact}}(\boldsymbol{\Theta}),
 \end{aligned}
 \label{eq:supp-dynamics}
\end{equation}
where $\hat{\mathbf{y}}_s = \mathbf{y}_s^n + h\mathbf{v}_s^n + h^2\mathbf{g}$ and $\mathbf{v}_s^{n+1} = (\mathbf{y}_s^{n+1}-\mathbf{y}_s^n)/h$. Kernels remain fixed within a rollout, so $\mathbf{y}=\mathbf{X}+\mathbf{B}\mathbf{w}$ yields a constant reduced mass matrix $\mathbf{M}_r=\mathbf{B}^\top\mathbf{M}\mathbf{B}$ across all $12K$ affine coordinates.

We use $h=0.05$\,s, $500$ integration samples, gravity, and a unilateral quadratic ground penalty. Pre-contact rigid free fall is evaluated analytically, while contact steps are solved with damped \texttt{fp64} Newton iterations under the spatially varying stabilized Neo-Hookean energy
\begin{equation}
 \begin{aligned}
 \Psi_{\mathrm{dyn}}(\mathbf{F})
 &= \frac{2\mu}{3}\!\left(I_1-3-\log\frac{I_1+1}{4}\right) \\
 &\quad - \mu(J-1) + \frac{1}{2}\!\left(\kappa+\frac{\mu}{6}\right)(J-1)^2,
 \end{aligned}
\end{equation}
where $I_1=\|\mathbf{F}\|_F^2$ and $J=\det\mathbf{F}$. For an image objective $f$ and exact step Hessians $\mathbf{H}_n$, the backward temporal adjoint satisfies
\begin{equation}
 \mathbf{H}_n^\top\boldsymbol{\lambda}_n
 = \nabla_{\mathbf{w}_n}f +
 \frac{\mathbf{M}_r}{h^2}
 (2\boldsymbol{\lambda}_{n+1}-\boldsymbol{\lambda}_{n+2}),
\end{equation}
with zero adjoints beyond the final supervised frame. Material gradients accumulate step residual derivatives against $\boldsymbol{\lambda}_n$; inertia, elastic energy, and 3DGS rendering all share the same continuous deformation field.

\begin{figure*}[t]
 \centering
 \includegraphics[width=0.70\textwidth]{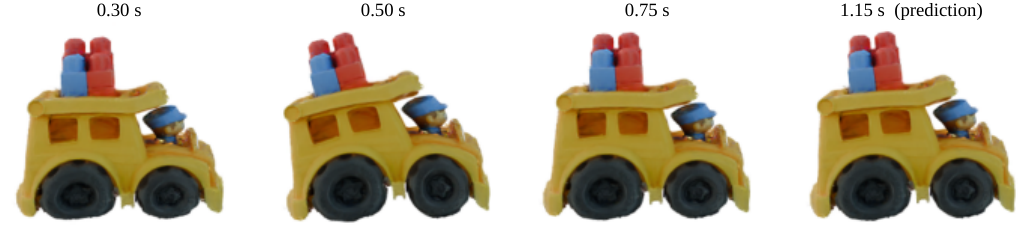}\\[0.5em]
 \includegraphics[width=0.84\textwidth]{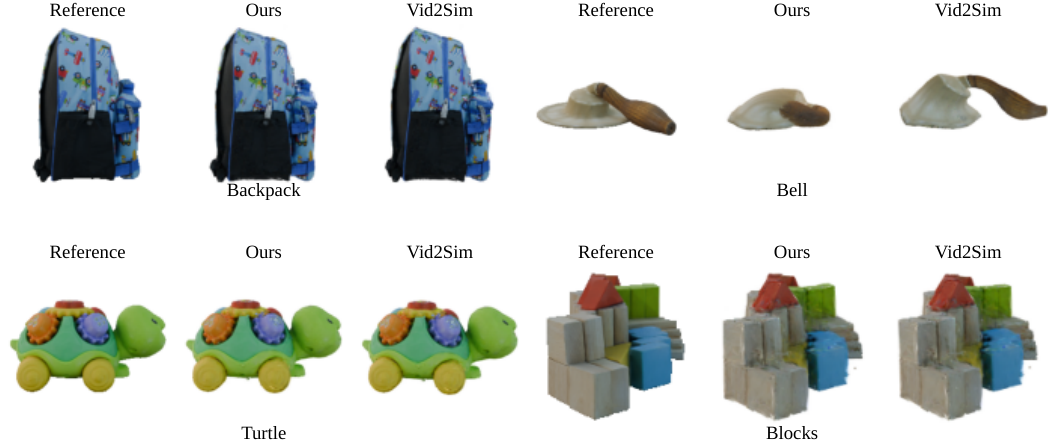}
 \caption{\textbf{Dynamic rollout and future-frame comparisons.} Top: Bus across three supervised times and autonomous prediction at $1.15$\,s (supervision ends at $0.75$\,s). Bottom: Reference, Ours, and Vid2Sim at future frame $20$ (camera $3$, matched crop and scale). Backpack, Bell, and Turtle show closer physical agreement, whereas Blocks favors Vid2Sim in PSNR ($1\times$ deformation; no future-frame image loss).}
 \label{fig:supp-vid2sim}
\end{figure*}

\subsection{Optimization Pipeline}
We optimize full-image negative PSNR over frames $1$--$15$ across all $12$ views, using frame $0$ as the rest state and rolling out frames $16$--$23$ autonomously (Fig.~\ref{fig:supp-vid2sim}, top). The static 3DGS appearance model is shared with Vid2Sim and held fixed during physical identification.

\paragraph{Initialization.}
A spatial lattice initializes $K=16$ Gaussian kernels ($K=17$ on Bell and Leather) and $16$ rest-space material anchors. We run a uniform-material fit followed by a spatial-material fit and retain the lower-loss candidate ($\approx 60$\,s total).

\paragraph{Adaptive refinement.}
Starting from this initialization, we calibrate ground contact and coarse material parameters, enrich the subspace to $K=24$ kernels placed at separated high image-sensitivity rest locations (fixed during subsequent rollouts), refine coarse parameters, and fit a regularized $64$-anchor log-space material correction via L-BFGS-B and the temporal adjoint,
\begin{equation}
 \begin{bmatrix}\log\mu_s\\ \log\kappa_s\end{bmatrix}
 =
 \begin{bmatrix}\log\mu_s^0\\ \log\kappa_s^0\end{bmatrix}
 + \sum_{a=1}^{64}\beta_a(\mathbf{X}_s)
 \begin{bmatrix}\theta_{a\mu}\\ \theta_{a\kappa}\end{bmatrix}.
\end{equation}

\begin{table}[t]
\centering
\footnotesize
\setlength{\tabcolsep}{4.5pt}
\caption{\textbf{Future-frame prediction and numerical consistency on the 12 Vid2Sim scenes.} Evaluated on frames 16--23 across all 12 views ($448\times 448$) without alignment. Bold marks the best score per object; the lower block reports 12-object means for numerical consistency and runtime (excluding rendering; Sec.~\ref{sec:supp-dynamics}).}
\label{tab:supp-vid2sim}
\begin{tabular}{@{}lrrrr@{}}
\toprule
& \multicolumn{2}{c}{PSNR (dB) $\uparrow$} & \multicolumn{2}{c}{Mask centroid (px) $\downarrow$} \\
\cmidrule(lr){2-3}\cmidrule(l){4-5}
Object & Ours & Vid2Sim & Ours & Vid2Sim \\
\midrule
Backpack & \textbf{30.51} & 28.94 & \textbf{0.30} & 0.32 \\
Bell & \textbf{22.96} & 19.98 & \textbf{6.60} & 16.38 \\
Blocks & 31.52 & \textbf{32.32} & \textbf{0.57} & \textbf{0.57} \\
Bus & 24.12 & \textbf{24.13} & \textbf{1.84} & 3.39 \\
Cream & \textbf{35.93} & 35.05 & \textbf{0.77} & 0.82 \\
Elephant & \textbf{20.65} & 19.79 & \textbf{4.95} & 5.49 \\
Grandfather & \textbf{25.87} & 24.71 & \textbf{2.41} & 3.32 \\
Leather & \textbf{31.29} & 30.48 & 0.47 & \textbf{0.46} \\
Lion & \textbf{22.15} & 21.11 & \textbf{3.64} & 8.46 \\
Mario & 19.83 & \textbf{19.86} & \textbf{6.13} & 6.73 \\
Sofa & 22.88 & \textbf{22.89} & \textbf{5.80} & 6.42 \\
Turtle & \textbf{32.51} & 28.59 & \textbf{0.36} & 1.63 \\
\midrule
\textbf{Mean} & \textbf{26.68} & 25.65 & \textbf{2.82} & 4.50 \\
\bottomrule
\end{tabular}
\par\vspace{5pt}
\begin{tabular}{@{}lrr@{}}
\toprule
12-Object Summary Metric & Ours & Vid2Sim \\
\midrule
Relative $F$ mismatch & $<10^{-12}$ & 0.0481 \\
Impulse residual & $<10^{-12}$ & 0.0087 \\
Prep.~+~fit time (s) & 319.22 & 483.12 \\
23-step rollout (s) & 0.837 & 0.283 \\
\bottomrule
\end{tabular}
\end{table}

\subsection{Vid2Sim Benchmark Evaluation}
We evaluate all $12$ GSO scenes from Vid2Sim~\cite{chen2025vid2sim} on future frames $16$--$23$ across all $12$ original views ($448\times 448$) without post-hoc alignment, reporting mean full-RGB PSNR and foreground mask centroid error ($\min\mathrm{RGB}<250/255$). We also measure deformation-gradient compatibility ($\epsilon_F$) and normalized external impulse balance ($\epsilon_P$) over the eight future steps as
\begin{equation}
 \begin{aligned}
 \epsilon_F &= \sqrt{\frac{\sum_{t,s}
 \|\mathbf{F}_{t,s}^{\mathrm{energy}}
 - \partial\mathbf{y}_{t,s}/\partial\mathbf{X}\|_F^2}
 {\sum_{t,s}\|\partial\mathbf{y}_{t,s}/\partial\mathbf{X}\|_F^2}}, \\
 \epsilon_P &= \frac{1}{8}\sum_{t=16}^{23}
 \frac{\|\mathbf{P}_t - \mathbf{P}_{t-1} - h\mathbf{f}_t^{\mathrm{ext}}\|}
 {hMg},
 \end{aligned}
\end{equation}
where $\mathbf{P}_t=\sum_s m_s\mathbf{v}_{t,s}$, $M=\sum_s m_s$, $g=9.8$, and $\mathbf{f}_t^{\mathrm{ext}}$ sums gravity and each method's ground contact force.

As shown in Table~\ref{tab:supp-vid2sim} and Fig.~\ref{fig:supp-vid2sim}, Ours improves mean future PSNR over Vid2Sim from $25.65$ to $26.68$\,dB and reduces centroid error from $4.50$ to $2.82$\,px, achieving higher PSNR on $8$ of $12$ objects (Blocks favors Vid2Sim by $0.79$\,dB; Bus, Mario, and Sofa are nearly tied). Our analytic deformation field guarantees kinematic compatibility by construction, and the converged reduced equilibrium keeps both the relative $\mathbf{F}$ mismatch and discrete impulse residual below $10^{-12}$; in contrast, Vid2Sim's separate skinning and Jacobian networks incur $4.81\%$ relative $\mathbf{F}$ mismatch and $0.87\%$ impulse residual.

\paragraph{Runtime.}
Mean preparation and fitting time across the $12$ scenes is $319.22$\,s for Ours versus $483.12$\,s for Vid2Sim (Table~\ref{tab:supp-vid2sim}), excluding the shared static-appearance frontend and rendering. For a $23$-step physics rollout (excluding setup and rendering), Vid2Sim takes $0.283$\,s and Ours takes $0.837$\,s.

\section{Limitations}
\label{sec:supp-limitations}

\paragraph{Identifiability and capture assumptions.}
Different internal material fields can produce similar observed surface motion, and estimated parameters can absorb errors in rest geometry, completed volume, support compliance, probe pose, and force calibration (as well as prior-assisted surface trajectories and scalar force magnitudes on PokeFlex). Held-out prediction and no-refit FEM replay validate effective physical response rather than guaranteeing unique recovery of true internal material properties.

\paragraph{Physical modeling and solver scope.}
Our quasi-static formulation omits rate-dependent viscoelasticity, hysteresis, friction, and self-collision, and keeps adapted subspaces frozen during material optimization (Sec.~\ref{sec:supp-freezing}). Material fitting operates under fixed time budgets, and predicted reaction forces remain sensitive to volumetric mesh resolution (Sec.~\ref{sec:supp-mesh-res}).

\end{document}